\pdfoutput=1
\PassOptionsToPackage{table}{xcolor}
\PassOptionsToPackage{expansion=false}{microtype}
\documentclass{style}
\usepackage[T1]{fontenc}
\usepackage{amsmath,amssymb}
\usepackage{graphicx}
\usepackage{booktabs}
\usepackage{multirow}
\usepackage{array}
\usepackage{adjustbox}
\usepackage{listings}
\usepackage{enumitem}
\usepackage{fontawesome5}
\usepackage{makecell}
\usepackage{pifont}
\usepackage{needspace}
\usepackage{microtype}
\usepackage[scaled=0.92]{zi4}

\makeatletter
\renewcommand{\BreakableUnderscore}{\leavevmode\prw@zbreak\textunderscore\discretionary{}{}{}\prw@zbreak}
\makeatother
\setlist{leftmargin=*,itemsep=2pt,topsep=2pt,parsep=0pt}

\definecolor{accentred}{HTML}{8C1515}
\colorlet{ourstint}{accentred!6}

\newcommand{\oursrow}{\rowcolor{ourstint}}
\newcommand{\method}{SwiftWAM}
\newcommand{\methodfast}{SwiftWAM-Async}

\title{\method{}: Rolling Multi-Horizon Latent World-Action\\
  Models from Scratch for Real-Time Manipulation}

\renewcommand{\authorfont}{\fontsize{11.5}{15}\selectfont}
\author{
  Hao~Chen\texorpdfstring{$^{1}$}{} \hspace{0.45cm}
  Guodong~Lv\texorpdfstring{$^{1}$}{} \hspace{0.45cm}
  Kewei~Zhang\texorpdfstring{$^{1}$}{}\\[2pt]
  Wenbo~Huang\texorpdfstring{$^{1}$}{} \hspace{0.45cm}
  Yintianrun~Zhang\texorpdfstring{$^{1}$}{} \hspace{0.45cm}
  Daquan~Zhou\texorpdfstring{$^{1,\dagger}$}{}
}

\affiliation[1]{Peking University}
\contribution[\dagger]{Corresponding author}

\DeclareRobustCommand{\metaicon}[1]{\makebox[1.15em][c]{\raisebox{-0.18em}{\includegraphics[width=0.92em,height=0.92em,keepaspectratio]{#1}}}\hspace{0.35em}}

\checkdata[\metaicon{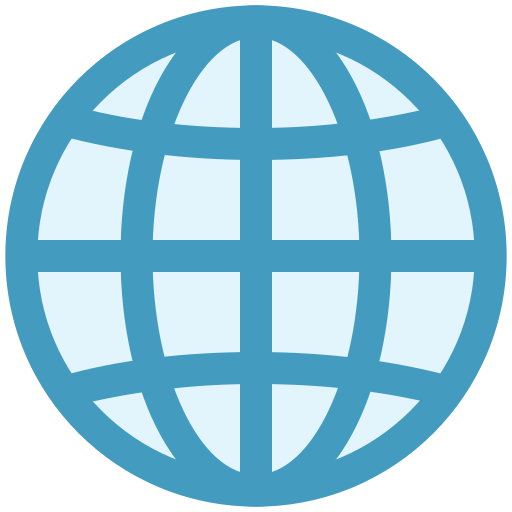}Project Page]{\href{https://dagroup-pku.github.io/SwiftWAM/}{\texttt{https://dagroup-pku.github.io/SwiftWAM/}}}
\checkdata[\metaicon{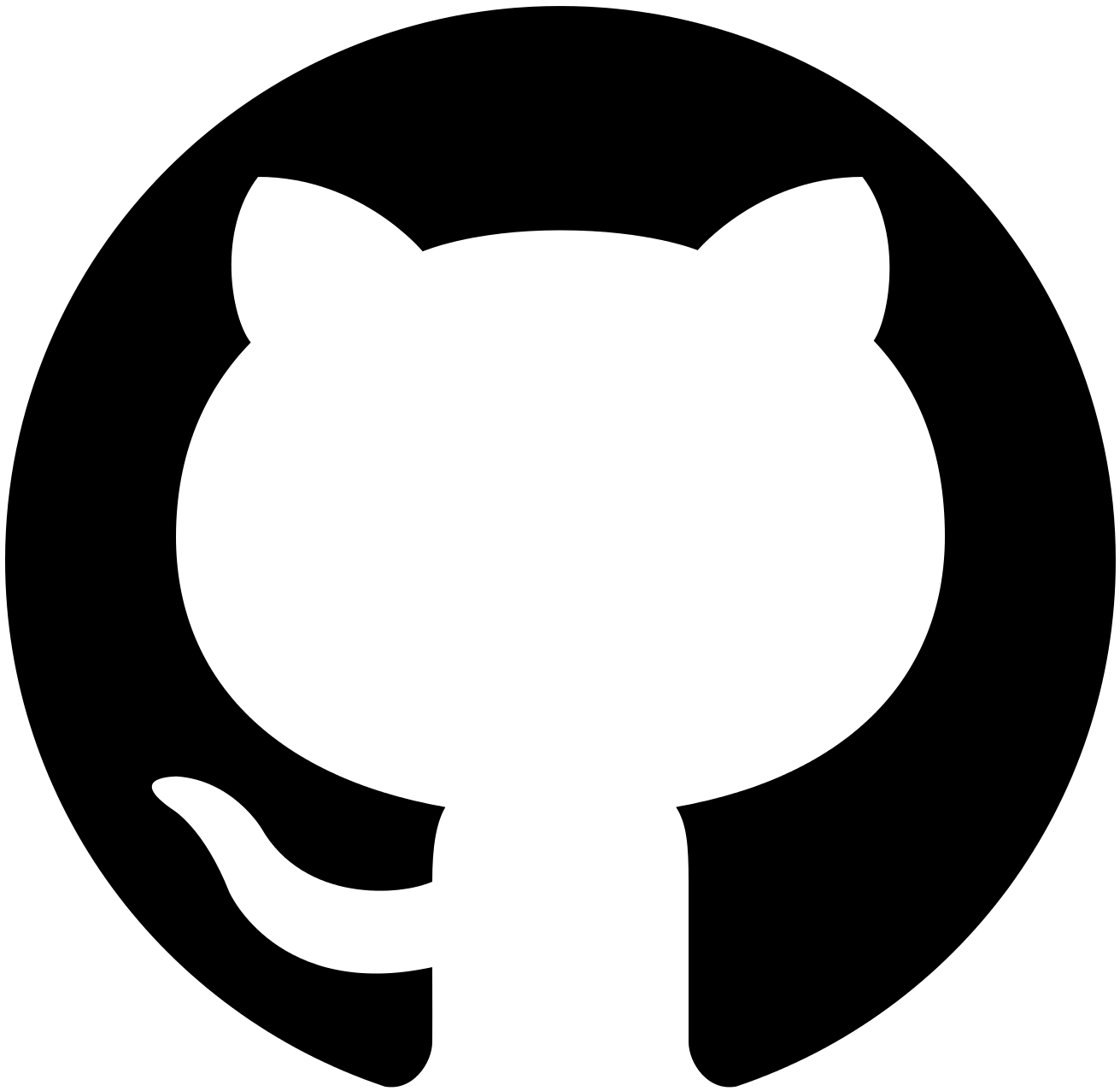}GitHub Repo]{\href{https://github.com/DAGroup-PKU/SwiftWAM}{\texttt{https://github.com/DAGroup-PKU/SwiftWAM}}}
\checkdata[\metaicon{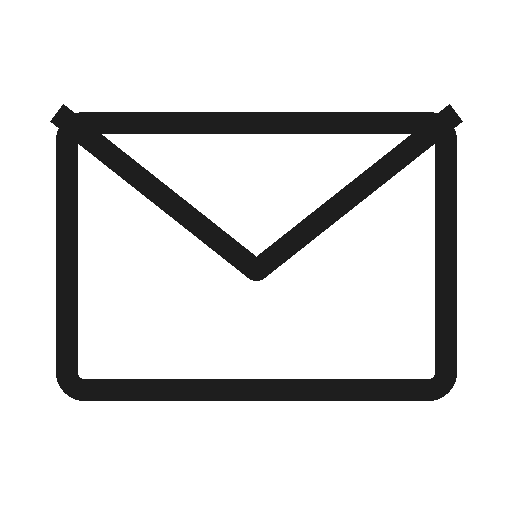}Corresponding Author]{\textcolor{pkured}{\texttt{Daquan Zhou}}}

\abstract{
While robot-use agents (RUAs) generalize broadly across tasks but run slowly, world-action models (WAMs) are better suited for fast, domain-specific execution.
Yet recent WAMs rely on multi-billion-parameter pretrained video or vision-language backbones, incurring heavy inference latency that hinders high-frequency closed-loop control on consumer GPUs.
To find the most efficient form of a WAM, we present \textbf{\method{}} (and its low-latency asynchronous variant \textbf{\methodfast{}}), a minimal latent flow-matching WAM trained from scratch on frozen compact visual features.
At each step, \method{} advances dense near-term and sparse far-horizon slots with a single rolling denoising step and passes only the near-term plan to a language-blind inverse dynamics model (IDM), while natively supporting feature canonicalization and full-episode memory.
On RoboTwin~2.0 C2R, \method{} outperforms matched from-scratch baselines across clean, 2D-augmented, and same-trajectory 3D re-rendered protocols, reaching 78.7\% average and surpassing several multi-billion pretrained models (including $\pi_{0.5}$ fine-tuned on the same 3D re-rendered data).
Across the LIBERO family, a 0.85B \method{} outperforms all standard-trained pretrained models on natural-language paraphrasing without paraphrase augmentation (80.7\%), matches or surpasses the 12.4B Fast-WAM across visual perturbation, relayout, and paraphrase suites, and reaches 97.1\% on LIBERO-Para with \methodfast{}.
With full-episode history, a 55M-WM \method{} reaches 66.4\% on MIKASA-Robo-VLA hidden-cue tasks, outperforming the memory-augmented MME-VLA baseline (21.0\%).
Deployed on a single RTX 4090, a 0.63B \methodfast{} runs closed-loop at 15--30\,Hz, smoothly completing long-horizon manipulation tasks.
}

\begin{document}

\maketitle

\suppressfloats[t]
\begin{figure}[t!]
  \centering
  \includegraphics[width=\linewidth]{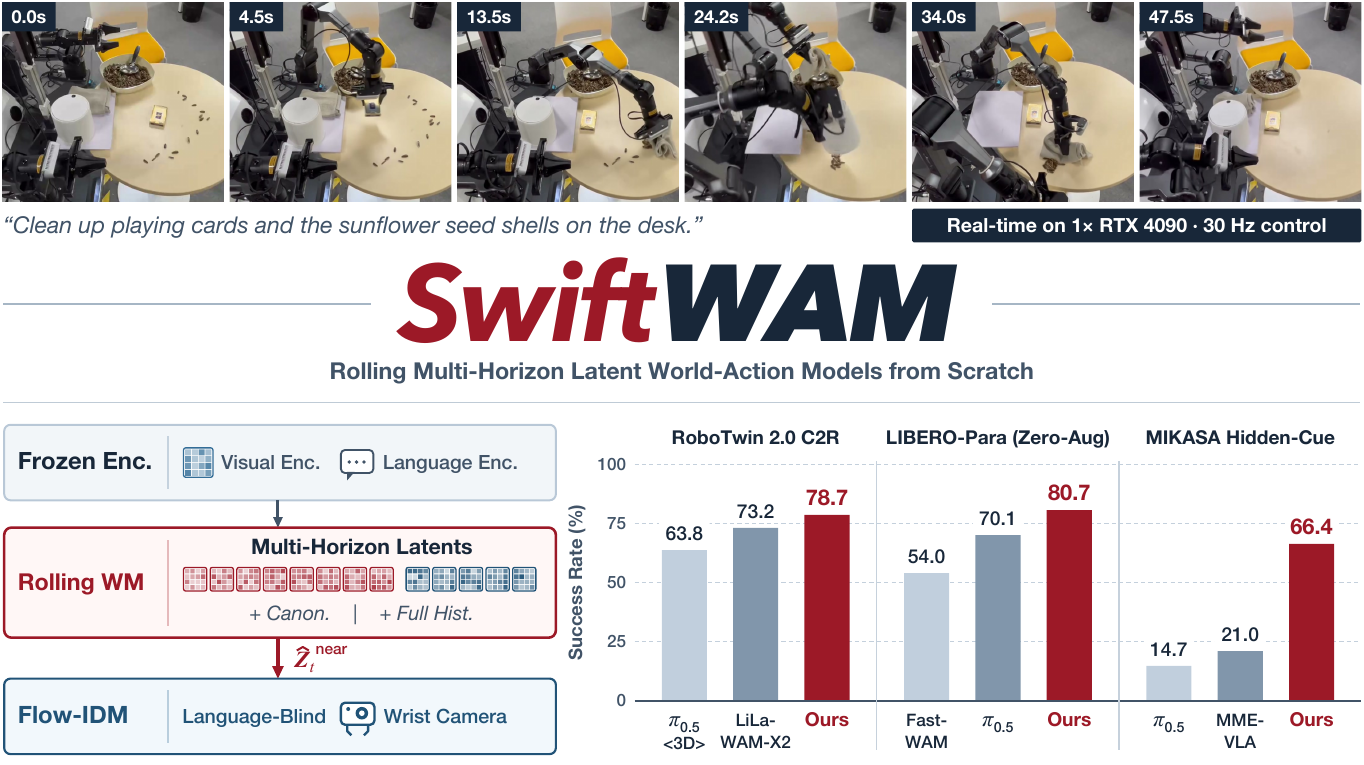}
  \caption{\textbf{\method{} at a glance.}
    \emph{Top:} Real-time bimanual tabletop cleanup on COBOT MAGIC driven by a single RTX 4090 (0.63B \methodfast{}).
    \emph{Bottom-left:} Compact from-scratch architecture combining frozen visual features, 1-NFE rolling multi-horizon prediction, and a language-blind wrist Flow-IDM.
    \emph{Bottom-right:} Cross-benchmark highlights on RoboTwin~2.0 C2R, zero-augmentation LIBERO-Para, and MIKASA-Robo-VLA hidden-cue memory (Ours uses \method{}-Hist on MIKASA).}
  \label{fig:teaser}
\end{figure}

\section{Introduction}
\label{sec:intro}

Robot-use agents (RUAs) generalize broadly across tasks through high-level planning and tool use, but their slow inference prevents high-frequency reactive control.
World-action models (WAMs), which jointly predict future visual states and robot actions~\cite{yuan2026fastwam,zhou2026rollingwam,agibot2026geact2,zheng2026phoenix}, are better suited for fast execution in domain-specific manipulation tasks.
However, most recent WAMs rely on multi-billion-parameter pretrained video diffusion or vision-language backbones, whose heavy memory footprint and inference latency hinder deployment on a single consumer GPU (e.g., an RTX 4090).
In practice, this forces policies to execute long action chunks, degrading responsiveness to dynamic disturbances and allowing execution errors to propagate to later steps.
If we train from scratch instead, how small can a WAM be while still solving diverse manipulation tasks at high control frequencies?

To address this question, we introduce \textbf{\method{}} and its asynchronous variant \textbf{\methodfast{}}, a minimal rolling multi-horizon latent flow-matching WAM trained completely from scratch.
Built on frozen compact visual features (DINOv2-S or DINOv3-S, 22M~\cite{oquab2023dinov2,simeoni2025dinov3}) and frozen Flan-T5-Large text embeddings~\cite{chung2022flant5}, \method{} trains a language-conditioned latent world model from random initialization: it performs a single neural function evaluation (1-NFE) per decision step along a shifted noise schedule on both near-term and sparse far-horizon slots.
On the action side, a lightweight, language-blind flow-matching inverse dynamics model (Flow-IDM) predicts actions from the near-term visual plan and current wrist and proprioceptive observations.
The same backbone also natively supports feature canonicalization to absorb appearance shifts and compressed full-episode history (\method{}-Hist) for long-horizon memory.
Because the world model requires no action inputs or action labels, this decoupled design naturally extends toward training on large-scale action-free videos, requiring only IDM adaptation downstream.

We evaluate \method{} across three simulation benchmark families and a real bimanual robot (Figure~\ref{fig:teaser}).
On the RoboTwin~2.0 (hereafter RoboTwin) official C2R benchmark (50 tasks)~\cite{chen2025robotwin2}, \method{} consistently outperforms matched from-scratch baselines across clean, 2D-augmented, and same-trajectory 3D re-rendered protocols (including baselines scaled to match our world-model backbone, LiLa-WAM-X and GAWM-X), reaching 78.73\% average (78.40\% for \methodfast{}) and outperforming the $\sim$3B pretrained $\pi_{0.5}$ (63.83\%) fine-tuned on the identical 3D re-rendered data by +14.9\,pp.
Across the LIBERO family~\cite{liu2023libero,fei2025liberoplus,zhou2025liberopro,kim2026liberopara}, a 0.85B \method{} reaches 80.7\% on LIBERO-Para without paraphrase augmentation (surpassing all standard-trained pretrained models) and 97.1\% with \methodfast{} trained on synthetic data.
Extended to full-episode history, a 55M-WM \method{}-Hist achieves 66.4\% on hidden-cue tasks in MIKASA-Robo-VLA~\cite{cherepanov2026mikasavla} (vs.\ 21.0\% for memory-augmented MME-VLA).
Capacity sweeps (\S\ref{sec:capacity}) further show that manipulation tasks do not require ten-billion-parameter backbones: compact visual features and far-horizon prediction slots let substantially smaller models achieve high accuracy.
On a real COBOT MAGIC bimanual platform with a single RTX 4090, a 0.63B \methodfast{} achieves low-latency closed-loop control at 15--30\,Hz across three multi-stage manipulation tasks (60.0--93.3\% success over 69 controlled trials).

Our main contributions are summarized as follows:
\begin{itemize}
  \item \textbf{Long-Range Context Relationships:} Through training-free horizon information probing and capacity sweeps on RoboTwin~2.0, we show that task-conditioning cues concentrate at far future horizons. Sparse far-horizon prediction reduces the model size needed for diverse manipulation tasks.
  \item \textbf{Efficient From-Scratch Training:} We build \method{} and \methodfast{}, a 1-NFE rolling multi-horizon latent world model paired with a language-blind wrist Flow-IDM on frozen compact visual features. Trained from scratch without video or VLM pretraining, it accommodates feature canonicalization, routes instructions through visual plans for paraphrase robustness, and runs at 15--30\,Hz on a single RTX 4090.
  \item \textbf{Competitive Cross-Benchmark Performance:} Across RoboTwin~2.0, LIBERO (Std, Plus, PRO, Para), and MIKASA-Robo-VLA under stratified data protocols, \method{} leads matched from-scratch baselines across every RoboTwin~2.0 C2R data tier and surpasses several multi-billion pretrained models on bimanual manipulation, zero-augmentation language paraphrasing, and hidden-cue memory.
\end{itemize}

\section{Related Work}
\label{sec:related}

\paragraph{\textbf{World-Action Models.}}
Existing robotic world-action models (WAMs) broadly follow two lines.
The first builds on multi-billion-parameter pretrained video diffusion or vision-language backbones to jointly predict future pixels or video latents alongside actions, including Fast-WAM~\cite{yuan2026fastwam}, Rolling-WAM~\cite{zhou2026rollingwam}, GE-Act~2.0~\cite{agibot2026geact2}, PrismWAM~\cite{xin2026prismwam}, SWAM~\cite{zhou2026swam}, and Phoenix~\cite{zheng2026phoenix}; however, their large backbone size hinders high-frequency closed-loop control for local deployment.
The second models compact dynamics in frozen visual feature spaces, such as DINO-WM~\cite{zhou2024dinowm}, FlowWM~\cite{porcher2026flowwm}, LaWAM~\cite{chen2026lawam}, GAWM~\cite{liu2026gawm}, LiLa-WAM~\cite{yang2026lilawam}, La-JEPA~\cite{clemente2026lajepa}, and E0.5~\cite{lai2026e05} with 3D geometric priors.
Recent works have also explored dense-near and sparse-far or multi-horizon prediction (Act2Goal~\cite{zhou2025act2goal}, GE-Act~2.0~\cite{agibot2026geact2}, HiLo-WAM~\cite{wang2026hilowam}, ThinkWAM~\cite{tang2026thinkwam}), the separate roles of future prediction during training versus inference (Zero-WAM~\cite{zhou2026zerowam}, VPP2~\cite{guo2026vpp2}, ViGAR~\cite{gong2026vigar}, ARPS~\cite{gu2026arps}, CompactWAM~\cite{li2026compactwam}, RelayWAM~\cite{wang2026relaywam}), and frame-residual prediction (ResWAM~\cite{fan2026reswam}, DiffWAM~\cite{zhang2026diffwam}), while JEPA Dots~\cite{pan2026jepadots} adopts the opposite split of a language-blind world model with a language-conditioned policy.
\method{} trains a minimal multi-horizon latent backbone completely from scratch and combines information-theoretic horizon analysis~\cite{catt2026forecastability} with capacity sweeps to examine how far-horizon slots and episode history reduce required model size.

\paragraph{\textbf{Rolling Denoising and Execution.}}
To lower per-step denoising latency in diffusion and flow-matching models, Diffusion Forcing~\cite{chen2024diffusionforcing} trains with per-frame independent noise levels for rolling updates, which Rolling-WAM~\cite{zhou2026rollingwam} and ReActWAM~\cite{guo2026reactwam} adopt for robotic action generation.
On the execution side, ACT~\cite{zhao2023act} uses action chunking with temporal ensembling (TE) to reduce compounding errors, and Real-Time Chunking (RTC)~\cite{black2025rtc} overlaps consecutive action chunks asynchronously to hide inference latency.
\methodfast{} pairs 1-NFE rolling multi-horizon updates under a shifted noise schedule with an asynchronous cached-plan pipeline to hide world-model latency.

\paragraph{\textbf{Language, Memory, and Robustness.}}
Recent robustness benchmarks (RoboTwin~2.0~\cite{chen2025robotwin2}, LIBERO-Plus~\cite{fei2025liberoplus}, LIBERO-PRO~\cite{zhou2025liberopro}, and LIBERO-Para~\cite{kim2026liberopara}) have shown that mainstream VLAs (OpenVLA-OFT~\cite{kim2025oft}, $\pi_0$/$\pi_{0.5}$~\cite{black2024pi0,pi2025pi05}, X-VLA~\cite{zheng2025xvla}) degrade under visual shifts, counterfactual relayouts, and language paraphrasing.
For instruction generalization, prior methods explore information bottlenecks (ECT~\cite{chen2026ect}, LangForce~\cite{lian2026langforce}) and counterfactual or paraphrase augmentation (LIBERO-CF~\cite{fang2026liberocf}, SWAM~\cite{zhou2026swam}, CoBoVLA~\cite{cobovla2026}, GSR-ParaVLA~\cite{yin2026gsr}, RageVLA~\cite{singh2026ragevla}); we show that a language-blind Flow-IDM bottleneck alone yields strong paraphrase robustness without paraphrase augmentation.
For long-horizon memory manipulation, MIKASA-Robo~\cite{cherepanov2025mikasa} and MIKASA-Robo-VLA~\cite{cherepanov2026mikasavla} provide dedicated benchmarks, while RoboMME/MME-VLA~\cite{mmevla2026}, Memory as a Clock~\cite{zhang2026clock}, RecallFlow~\cite{zhang2026recallflow}, and ActMem~\cite{dong2026actmem} introduce specialized external memory modules.
\method{}-Hist instead extends the same rolling backbone with compressed full-episode history, without an extra memory head.

\section{Method}
\label{sec:method}

This section describes the \method{} architecture (\S\ref{sec:arch}), the training-free information analysis used to set prediction horizons and history length (\S\ref{sec:motivation}), and our training recipe and real-time deployment pipeline (\S\ref{sec:recipe_deploy}).

\subsection{Model Architecture}
\label{sec:arch}

\begin{figure}[t]
  \centering
  \includegraphics[width=\linewidth]{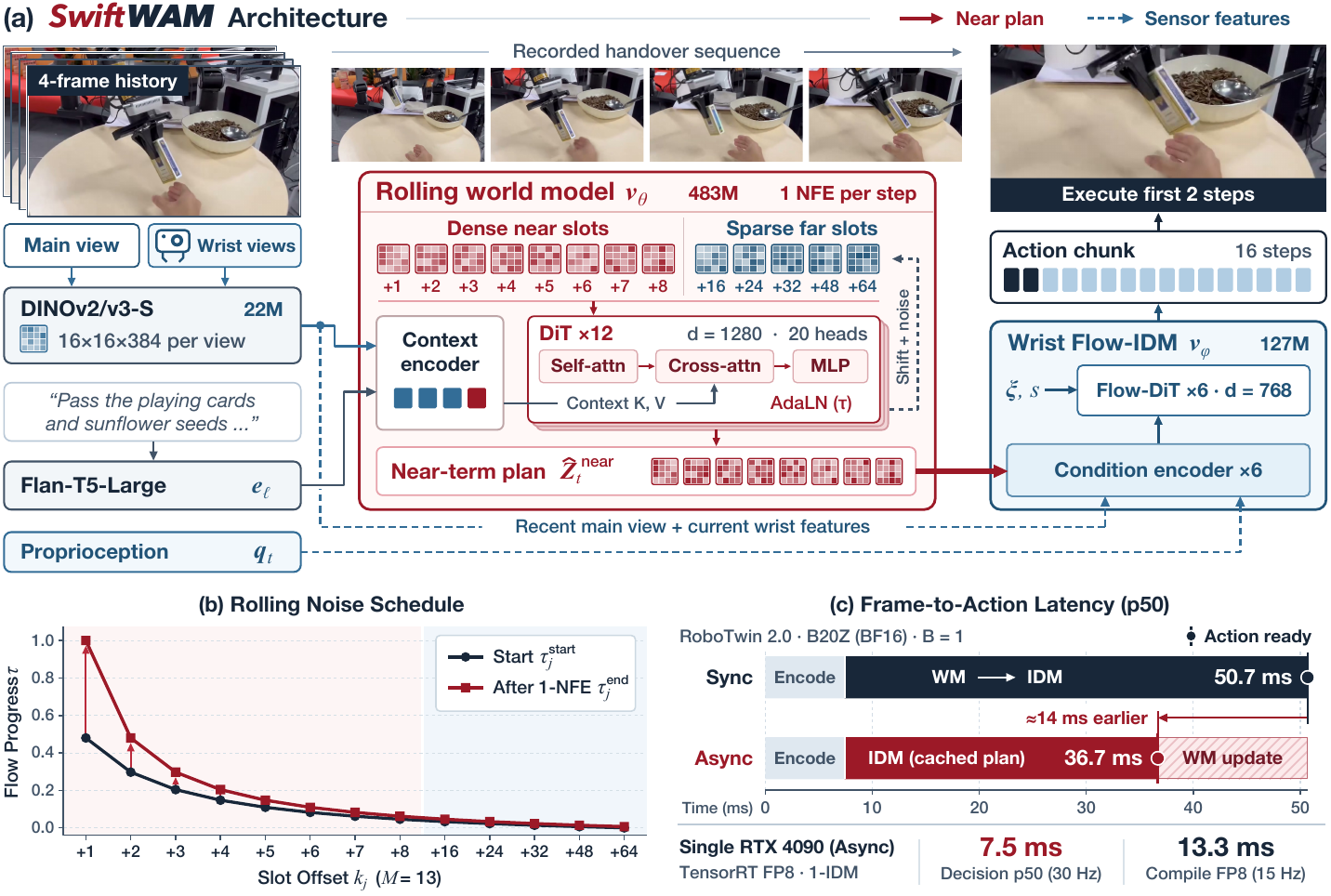}
  \caption{\textbf{Overview of SwiftWAM and SwiftWAM-Async.}
    (a)~A frozen-feature rolling multi-horizon world model produces near-term visual plans $\hat{\mathbf{Z}}_t^{\text{near}}$ for a lightweight language-blind wrist Flow-IDM.
    (b)~Rolling noise schedule $\sigma_{13}(u)$ (Eq.~\eqref{eq:shift}) across dense near ($+1$ to $+8$) and sparse far ($+16$ to $+64$) slots per 1-NFE step.
    (c)~Asynchronous decoupling overlaps WM updates with cached-plan IDM decoding, taking the WM off the critical path (Table~\ref{tab:efficiency}).}
  \label{fig:method}
\end{figure}

As shown in Figure~\ref{fig:method}(a), \method{} decouples visual planning from action execution into two compact modules: a rolling multi-horizon flow-matching world model (WM) operating in a frozen latent feature space, and a language-blind inverse dynamics model (Flow-IDM) that reads only the near-term visual plan.

\paragraph{\textbf{Latent Features and Slots.}}
At decision step $t$, a frozen lightweight vision encoder $\mathcal{E}_{\text{vis}}$ (DINOv2-S~\cite{oquab2023dinov2} or DINOv3-S~\cite{simeoni2025dinov3}, 22M parameters; Appendix~\ref{app:impl}) encodes the main and wrist camera images into $16{\times}16$ spatial feature grids $\mathbf{z}_t, \mathbf{w}_t \in \mathbb{R}^{N_p \times D}$ ($N_p{=}256, D{=}384$).
Language instructions $\ell$ are encoded by a frozen Flan-T5-Large (341M)~\cite{chung2022flant5} into $\mathbf{e}_\ell = \mathcal{E}_{\text{lang}}(\ell)$ and injected into the world model via cross-attention.
We write the visual conditioning context as $\mathcal{C}_t = (\mathcal{H}_t, \mathbf{w}_t)$, where standard tasks use a short recent window $\mathcal{H}_t = \{\mathbf{z}_{t-H+1}, \dots, \mathbf{z}_t\}$ ($H{=}4$), and the long-context variant (\method{}-Hist) replaces it with spatially pooled full-episode history $\mathcal{H}_t = \mathrm{Pool}(\mathbf{z}_{0:t})$ (Appendix~\ref{app:impl}).
Wrist features $\mathbf{w}_t$ serve only as current-step conditioning; the world model does not predict future wrist frames, as jointly predicting wrist views degrades main-view planning (Appendix~\ref{app:ablations}).

The future slot set $\mathcal{S} = \mathcal{S}_{\text{near}} \cup \mathcal{S}_{\text{far}} = \{k_0 < k_1 < \dots < k_{M-1}\}$ combines dense near-term slots $\mathcal{S}_{\text{near}} = \{1, 2, \dots, 8\}$ with sparse far-horizon slots $\mathcal{S}_{\text{far}}$.
Guided by the conditional information saturation ranges in \S\ref{sec:motivation}, we set $\mathcal{S}_{\text{far}} = \{16, 24, 32\}$ ($M{=}11$) on LIBERO and $\mathcal{S}_{\text{far}} = \{16, 24, 32, 48, 64\}$ ($M{=}13$) on the longer trajectories of RoboTwin~2.0.
When built-in feature canonicalization is enabled, an additional clean current-frame slot $k{=}0$ is prepended.
We denote the target future latent sequence as $\mathbf{Z}_t = \{\mathbf{z}_{t+k_j}\}_{j=0}^{M-1}$.

\paragraph{\textbf{Rolling Flow-Matching Training.}}
The world model $v_\theta$ is a DiT-style Transformer trained from random initialization using linear flow matching ($\tau{=}0$ for Gaussian noise, $\tau{=}1$ for clean features).
To support smooth near-term refinement alongside single-step far-goal reconstruction, we apply a noise-biased shifted schedule (fixed $\alpha = 13$):
\begin{equation}
  \sigma_\alpha(u) \;=\; \frac{u}{\alpha - (\alpha - 1)u}, \qquad u \in [0,1].
  \label{eq:shift}
\end{equation}
During training, each sample uses a monotonic rolling noise profile with probability $p_{\text{roll}} = 0.5$: we draw $u_0,\dots,u_{M-1} \stackrel{\text{i.i.d.}}{\sim} \mathcal{U}(0,1)$, sort them in descending order $u_{(0)} \ge \dots \ge u_{(M-1)}$, and set $\tau_j = \sigma_\alpha(u_{(j)})$ so near slots are always cleaner than far slots.
With probability $1 - p_{\text{roll}}$, all slots share a synchronous time $\tau_j = \tau_0$ to cover episode cold starts.
Forming linear interpolants $\mathbf{x}_j^{(\tau_j)} = (1 - \tau_j)\boldsymbol{\epsilon}_j + \tau_j \mathbf{z}_{t+k_j}$ ($\boldsymbol{\epsilon}_j \sim \mathcal{N}(\mathbf{0}, \mathbf{I})$) and target velocities $\mathbf{v}_j^\star = \mathbf{z}_{t+k_j} - \boldsymbol{\epsilon}_j$, we minimize the horizon-weighted velocity loss:
\begin{equation}
  \mathcal{L}_{\text{WM}}(\theta) \;=\; \mathbb{E}_{t,\,\boldsymbol{\tau},\,\boldsymbol{\epsilon}}\!\left[
    \frac{1}{M}\sum_{j=0}^{M-1} w_j\,\big\|v_\theta\big(\mathbf{X}^{(\boldsymbol{\tau})}, \boldsymbol{\tau};\, \mathcal{C}_t, \mathbf{e}_\ell\big)_j - \mathbf{v}_j^\star\big\|_2^2
  \right],
  \label{eq:lwm}
\end{equation}
where $\mathbf{X}^{(\boldsymbol{\tau})} = \{\mathbf{x}_j^{(\tau_j)}\}_{j=0}^{M-1}$ and $w_j \propto \max(k_j,1)^{0.5}$ (normalized to unit mean; Appendix~\ref{app:impl}).
During training, we apply language dropout ($\mathbf{e}_\ell \leftarrow \varnothing$) for classifier-free guidance (CFG) and add text-embedding noise to improve paraphrase generalization (Appendix~\ref{app:impl}).

\paragraph{\textbf{1-NFE Rolling Inference.}}
At test time, the world model maintains a cache of clean one-step latent estimates indexed by absolute future time, initialized synchronously at episode start via 4-step Euler integration (Appendix~\ref{app:impl}).
At each subsequent decision step $t$, the cache advances by one frame.
Each slot $k_j$ retrieves its cached estimate $\tilde{\mathbf{z}}_{t+k_j}$ (borrowing the nearest cached estimate within $\pm 8$ frames when an exact entry is absent for sparse far offsets), re-noises it with fresh Gaussian noise $\boldsymbol{\epsilon}_j \sim \mathcal{N}(\mathbf{0}, \mathbf{I})$ to $\tau_j^{\text{start}} = \sigma_\alpha(1 - \frac{j+1}{M})$ (or $0$ if uncached), and takes a single batched CFG-guided Euler step ($\tilde{v}_\theta = v_\theta^{\varnothing} + \gamma(v_\theta^{\ell} - v_\theta^{\varnothing})$) to read out the updated clean visual plan $\hat{\mathbf{Z}}_t = \{\hat{\mathbf{z}}_{t+k_j}\}_{j=0}^{M-1}$:
\begin{equation}
  \mathbf{x}_j \;=\; \tau_j^{\text{start}}\,\tilde{\mathbf{z}}_{t+k_j} + \big(1 - \tau_j^{\text{start}}\big)\,\boldsymbol{\epsilon}_j, \qquad
  \hat{\mathbf{z}}_{t+k_j} \;=\; \mathbf{x}_j + \big(1 - \tau_j^{\text{start}}\big)\,\tilde{v}_{\theta, j}\big(\mathbf{X}, \boldsymbol{\tau}^{\text{start}};\, \mathcal{C}_t, \mathbf{e}_\ell\big),
  \label{eq:roll_step}
\end{equation}
where $\mathbf{X} = \{\mathbf{x}_j\}_{j=0}^{M-1}$, and $\hat{\mathbf{Z}}_t$ is written back to the cache.
Under this shifted schedule (Figure~\ref{fig:method}(b)), near slots start partially denoised for coherent step-to-step refinement, whereas sparse far slots refresh from near-noise every step without dragging stale long-term caches.

\paragraph{\textbf{Wrist Flow-IDM.}}
The action decoder $v_\phi$ is a lightweight conditional flow-matching network conditioned only on recent main-camera features $\mathcal{H}_t^{\text{IDM}} = \mathbf{z}_{t-3:t}$, the 8-frame near-term visual plan ($\mathbf{Z}_t^{\text{near}} = \{\mathbf{z}_{t+1}, \dots, \mathbf{z}_{t+8}\}$ during training, replaced by $\hat{\mathbf{Z}}_t^{\text{near}}$ at test time), current wrist features $\mathbf{w}_t$, and proprioception $\mathbf{q}_t$; it receives neither language embeddings $\mathbf{e}_\ell$ nor far slots.
For a $K$-step action chunk $\mathbf{a}_t = \mathbf{a}_{t:t+K-1} \in \mathbb{R}^{K\times d_a}$ (16 low-level control steps spanning the 8 near-term visual frames), it is trained independently on ground-truth future features along $\mathbf{a}_t^{(s)} = (1-s)\boldsymbol{\xi} + s\mathbf{a}_t$ ($s \in [0,1], \boldsymbol{\xi}\sim\mathcal{N}(\mathbf{0},\mathbf{I})$):
\begin{equation}
  \mathcal{L}_{\text{IDM}}(\phi) \;=\; \mathbb{E}_{t,\,s,\,\boldsymbol{\xi}}\!\left[
    \big\|v_\phi\big(\mathbf{a}_t^{(s)}, s;\, \mathcal{H}_t^{\text{IDM}}, \mathbf{Z}_t^{\text{near}}, \mathbf{w}_t, \mathbf{q}_t\big) - (\mathbf{a}_t - \boldsymbol{\xi})\big\|_2^2
  \right].
  \label{eq:lidm}
\end{equation}
Inference executes short action chunks (with optional temporal ensembling); deployment settings, extensions (feature canonicalization and full-episode history), and full parameter breakdowns are listed in Table~\ref{tab:efficiency} and Appendix~\ref{app:impl}.

\subsection{Conditioning Information Across Horizons}
\label{sec:motivation}

\begin{figure}[t]
  \centering
  \includegraphics[width=\linewidth]{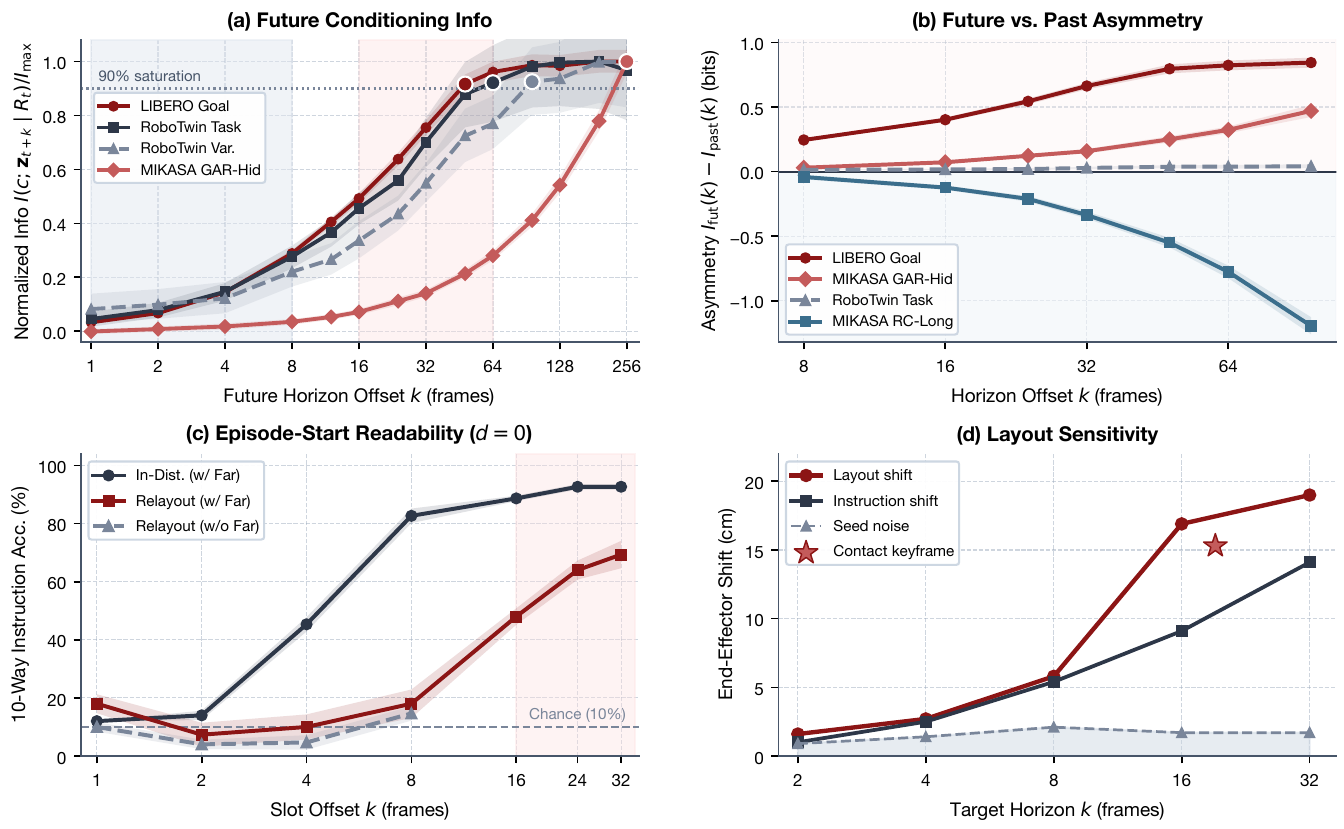}
  \caption{\textbf{Conditioning information across prediction and history horizons.}
    (a)~Normalized future conditional mutual information $\hat{I}(c;\,\mathbf{z}_{t+k}\mid R_t)/\hat{I}_{\max}$ across benchmarks, with circled 90\% saturation horizons $k_{90}$.
    (b)~Future--past asymmetry $I_{\text{fut}}(k)-I_{\text{past}}(k)$ separating forward-planning suites from history-dependent MIKASA RC-Long.
    (c)~Episode-start ($d{=}0$) 10-way instruction readability on PRO-Pos relayouts across slots.
    (d)~End-effector layout sensitivity across target horizons alongside seed noise and contact keyframes.}
  \label{fig:horizon_info}
\end{figure}

Following the conditional forecastability framework~\cite{catt2026forecastability}, we run a training-free information-theoretic probe across all three benchmark families before training any policy.
Let $R_t = (\mathbf{z}_{t-3:t}, \mathbf{q}_{t-3:t})$ denote recent observations and proprioception, and $c$ the task condition.
Using lightweight MLP probes trained with trajectory-level 5-fold cross-validation, we compute a predictive conditional mutual information estimate (in bits) between a future or past frame $\mathbf{z}_{t\pm k}$ and the task condition $c$:
\begin{equation}
  \hat{I}(c;\, \mathbf{z}_{t\pm k} \mid R_t) \;=\; \frac{1}{\ln 2}\Big(\mathcal{H}_{\text{CE}}(c \mid R_t) - \mathcal{H}_{\text{CE}}(c \mid R_t, \mathbf{z}_{t\pm k})\Big).
  \label{eq:cmi}
\end{equation}
From this profile, we measure the 90\% saturation horizon $k_{90} = \min\{k : \hat{I}(c;\,\mathbf{z}_{t+k}\mid R_t) \ge 0.90\,\hat{I}_{\max}\}$ (with $\hat{I}_{\max} = \max_{k'}\hat{I}(c;\,\mathbf{z}_{t+k'}\mid R_t)$) and the future--past asymmetry $\Delta_{\text{asym}} = \frac{1}{|\mathcal{K}|}\sum_{k\in\mathcal{K}}(\hat{I}(c;\,\mathbf{z}_{t+k}\mid R_t) - \hat{I}(c;\,\mathbf{z}_{t-k}\mid R_t))$ over mid-to-far offsets $\mathcal{K} = \{16, 24, 32, 48, 64, 96\}$.

As shown in Figure~\ref{fig:horizon_info}, the resulting profiles are consistent across DINOv3-S and DINOv2-S.
Future conditional information is small at immediate offsets ($k \le 4$) and rises monotonically with $k$ (Figure~\ref{fig:horizon_info}(a)), with the 90\% saturation point shifting from LIBERO Goal ($k_{90}{=}48$) to RoboTwin~2.0 ($k_{90}{=}64\text{--}96$) and MIKASA ($k_{90}{=}256$).
Model- and behavior-layer checks on counterfactual relayouts (PRO-Pos) show the same pattern: at episode start ($d{=}0$), 10-way instruction accuracy decoded from world-model slots stays near chance on near slots (7--18\%) but rises to 48--69\% on far slots (Figure~\ref{fig:horizon_info}(c)), and behavior-layer layout sensitivity $d_{\text{sw}}$ jumps from 5.8\,cm at $k{=}8$ to 16.9--19.0\,cm for $k{\ge}16$ (9.9$\times$ seed noise, Figure~\ref{fig:horizon_info}(d)).
Meanwhile, future--past asymmetry $\Delta_{\text{asym}}$ is strongly positive on LIBERO Goal (+0.68\,bit), nearly symmetric on RoboTwin (+0.03\,bit), and flips negative on MIKASA RC-Long ($-$0.53\,bit, where the start frame accounts for 84\% of conditional entropy, Figure~\ref{fig:horizon_info}(b)).
Positive asymmetry indicates forward-planning tasks suited to far slots, whereas negative asymmetry indicates that long-range history is needed (\S\ref{sec:res_mikasa}).

\subsection{Recipe and Deployment}
\label{sec:recipe_deploy}

\paragraph{\textbf{Two-Stage From-Scratch Training.}}
Stage~1 trains the multi-horizon world model using only main-view history and language conditioning (hyperparameters in Appendix~\ref{app:impl}).
Stage~2 adds current-frame wrist conditioning (and the built-in $t{+}0$ canonicalization slot on RoboTwin) for joint fine-tuning.
The wrist Flow-IDM is trained separately on frozen visual features.

\paragraph{\textbf{Asynchronous Real-Time Deployment.}}
Standard synchronous inference (\method{}) runs visual encoding, 1-NFE WM update, and IDM decoding sequentially at every step.
As shown in Figure~\ref{fig:method}(c), \methodfast{} folds RoboTwin feature canonicalization into the WM's $t{+}0$ slot and lets the lightweight wrist Flow-IDM decode actions immediately from the cached near-term plan of the previous cycle (shifted by one frame) together with the latest wrist and proprioceptive observations.
The current-step WM update then runs asynchronously after the action is issued, taking the world model off the critical path (\S\ref{sec:real_robot}, \S\ref{sec:efficiency}).

\section{Experiments}
\label{sec:experiments}

\subsection{Benchmark and Protocol}
\label{sec:setup}

We evaluate \method{} across three simulation benchmark families and a physical bimanual robot.
Simulation benchmarks include RoboTwin~2.0 official C2R (50 tasks $\times$ 100 Easy + 100 Hard, 10,000 episodes)~\cite{chen2025robotwin2}; the LIBERO family, including Standard (2,000 episodes)~\cite{liu2023libero}, LIBERO-Plus (10,030 episodes)~\cite{fei2025liberoplus}, four LIBERO-PRO suites (6,000 episodes each)~\cite{zhou2025liberopro}, official LIBERO-Para (4,092 episodes)~\cite{kim2026liberopara}, plus multi-initial-state paraphrasing (Para$^\dagger$, 2,000 episodes) and layout-following (LGX$^\dagger$, 1,020 episodes); and MIKASA-Robo-VLA for long-horizon memory (14 tasks $\times$ 100 episodes)~\cite{cherepanov2026mikasavla}.

Main tables for RoboTwin~2.0 and LIBERO separate \emph{Pretrained Models} from \emph{From Scratch} methods and stratify training data into four tiers: standard official demonstrations (tagged <Clean> on RoboTwin and <Std> on LIBERO); offline 2D pixel augmentation without re-rendering (<2D>, applying color, lighting, and occlusion perturbations); clean-trajectory 3D visual re-rendering (<3D>, keeping the clean action trajectories unchanged while randomizing scene appearance in simulation); and synthetic LIBERO augmentation (<Synth>, adding $\sim$31k rendered domain-randomization, object-relayout, and cross-task scene demonstrations plus text-only instruction paraphrasing).
Paired statistical tests, training seed counts, hardware calibration, and simulator audits are provided in Appendix~\ref{app:impl}.

\subsection{Main Results on RoboTwin 2.0}
\label{sec:res_robotwin}

\begin{table}[tbp]
  \centering
  \caption{\textbf{RoboTwin 2.0 official C2R benchmark (50 tasks $\times$ 100 episodes for Easy and Hard).}
    \emph{Pretrained Models} use clean-50 (except $\pi_{0.5}$ <3D>, fine-tuned on the identical 3D data); \emph{From Scratch} trains all policy/WM weights from random init with tags <Clean> (clean-50), <2D> (+ 2D pixel aug.), and <3D> (+ clean-trajectory 3D re-rendering).
    LiLa-WAM-X and GAWM-X scale baseline parameters to match our WM backbone ($\sim$0.48B); the bottom block aligns total trainable parameters (0.86B baselines vs.\ 0.61B single-IDM SwiftWAM).
    \textbf{Bold} / \underline{underlined}: best / second-best among main \emph{From Scratch} rows; $^{\star}$: published/leaderboard figures~\cite{chen2025robotwin2,clemente2026lajepa}. Hardware calibration, encoder ablations, and parameter counts are in Tables~\ref{tab:ablations}--\ref{tab:efficiency} and Appendix~\ref{app:impl}.}
  \label{tab:robotwin}
  \footnotesize
  \renewcommand{\arraystretch}{0.93}
  \setlength{\tabcolsep}{7.5pt}
  \begin{adjustbox}{max width=\linewidth}
  \begin{tabular}{@{}lccc@{}}
    \toprule
    \textbf{Method} & \textbf{Easy (\%)} & \textbf{Hard (\%)} & \textbf{Avg (\%)} \\
    \midrule
    \multicolumn{4}{@{}l}{\textit{\textbf{Pretrained Models}}} \\
    StarVLA~\cite{clemente2026lajepa}$^{\star}$ & 58.1 & 10.6 & 34.4 \\
    Fast-WAM~\cite{yuan2026fastwam}$^{\star}$ & 77.76 & 1.92 & 39.84 \\
    X-VLA~\cite{zheng2025xvla} / X-WAM (Board)$^{\star}$ & 67.96 / 69.98 & 20.95 / 25.84 & 44.45 / 47.91 \\
    $\pi_{0.5}$~\cite{pi2025pi05}$^{\star}$ & 70.66 & 46.00 & 58.33 \\
    $\pi_{0.5}$ <3D>~\cite{pi2025pi05} & 68.98 & 58.68 & 63.83 \\
    4D-WAM / WorldLA (Board)$^{\star}$ & 81.50 / 82.18 & 41.80 / 46.74 & 61.65 / 64.46 \\
    E0.5~\cite{lai2026e05}$^{\star}$ \textit{(3D VGGT)} & 89.90 & 50.09 & 70.00 \\
    PrismWAM~\cite{xin2026prismwam}$^{\star}$ \textit{(Depth)} & 87.98 & 53.16 & 70.57 \\
    ViGAR~\cite{gong2026vigar}$^{\star}$ & 82.00 & 67.02 & 74.51 \\
    SWAM~\cite{zhou2026swam}$^{\star}$ & 88.10 & 61.56 & 74.83 \\
    EWAM (Board)$^{\star}$ & 82.16 & 72.08 & 77.12 \\
    Phoenix~\cite{zheng2026phoenix}$^{\star}$ & 86.54 & 72.42 & 79.48 \\
    GE-Act 2.0~\cite{agibot2026geact2}$^{\star}$ & 88.54 & 81.48 & 85.01 \\
    \midrule
    \multicolumn{4}{@{}l}{\textit{\textbf{From Scratch}}} \\
    DP / ACT / DP3 (single-task) <Clean>$^{\star}$ & 28.0 / 29.7 / 55.2 & 0.6 / 1.7 / 5.0 & 14.3 / 15.7 / 30.1 \\
    LiLa-WAM <Clean>~\cite{yang2026lilawam} & 69.30 & 5.70 & 37.50 \\
    GAWM-S <Clean>~\cite{liu2026gawm} & 72.96 & 5.26 & 39.11 \\
    \oursrow SwiftWAM <Clean> & 83.92 & 11.96 & 47.94 \\
    \oursrow SwiftWAM-Async <Clean> & 84.48 & 12.56 & 48.52 \\
    \addlinespace[2.5pt]
    LiLa-WAM <2D>~\cite{yang2026lilawam} & 74.24 & 13.16 & 43.70 \\
    GAWM-S <2D>~\cite{liu2026gawm} & 75.06 & 13.18 & 44.12 \\
    La-JEPA <2D>~\cite{clemente2026lajepa}$^{\star}$ & \textbf{86.2} & 35.4 & 60.8 \\
    \oursrow SwiftWAM <2D> & \underline{85.82} & 36.08 & 60.95 \\
    \oursrow SwiftWAM-Async <2D> & 84.40 & 35.38 & 59.89 \\
    \addlinespace[2.5pt]
    LiLa-WAM <3D>~\cite{yang2026lilawam} & 79.90 & 64.66 & 72.28 \\
    LiLa-WAM-X <3D>~\cite{yang2026lilawam} & 79.56 & 65.72 & 72.64 \\
    GAWM-S <3D>~\cite{liu2026gawm} & 81.92 & 63.04 & 72.48 \\
    GAWM-X <3D>~\cite{liu2026gawm} & 81.80 & 65.42 & 73.61 \\
    \oursrow SwiftWAM <3D> & 85.36 & \underline{72.10} & \textbf{78.73} \\
    \oursrow SwiftWAM-Async <3D> & 84.22 & \textbf{72.58} & \underline{78.40} \\
    \midrule
    \multicolumn{4}{@{}l}{\textit{\textbf{Full-Parameter Alignment}}} \\
    GAWM-X2 <3D>~\cite{liu2026gawm} \textit{(0.86B)} & 72.86 & 57.52 & 65.19 \\
    LiLa-WAM-X2 <3D>~\cite{yang2026lilawam} \textit{(0.86B)} & 80.44 & 65.86 & 73.15 \\
    \oursrow SwiftWAM <3D> \textit{(0.61B)} & \textbf{83.20} & \textbf{70.70} & \textbf{76.95} \\
    \bottomrule
  \end{tabular}
  \end{adjustbox}
\end{table}

Table~\ref{tab:robotwin} reports full official C2R results on RoboTwin~2.0, where all \method{} rows use frozen DINOv2-S.
Under clean demonstrations only, \method{} reaches 83.92 / 11.96 / 47.94\% and \methodfast{} reaches 84.48 / 12.56 / 48.52\%, leading LiLa-WAM~\cite{yang2026lilawam} (37.50\%) by +10.4--11.0\,pp and GAWM-S~\cite{liu2026gawm} (39.11\%) by +8.8--9.4\,pp under the 50-demo-per-task clean protocol, and outperforming 7.8B StarVLA (34.4\%) and 12.4B Fast-WAM (39.84\%).
Adding offline 2D pixel augmentation raises \method{} to 85.82 / 36.08 / 60.95\% (\methodfast{} 59.89\%), surpassing pretrained $\pi_{0.5}$ (58.33\%), matching V-JEPA~2.1-L + LoRA La-JEPA~\cite{clemente2026lajepa} (60.8\%), and leading LiLa-WAM (43.70\%) by +17.34\,pp and GAWM-S (44.12\%) by +16.90\,pp.
A held-out augmentation check rules out memorization of the 2D copies (Appendix~\ref{app:ablations}).

With clean-trajectory 3D visual re-rendering (no new action trajectories), LiLa-WAM (72.28\%) and GAWM-S (72.48\%) both improve and tie.
Scaling their trainable parameters 2.8$\times$--8.8$\times$ to match our world-model backbone ($\sim$0.48B, excluding IDMs) yields only small gains (LiLa-WAM-X 72.64\%, GAWM-X 73.61\%), still trailing \method{} (85.36 / 72.10 / 78.73\%) and \methodfast{} (84.22 / 72.58 / 78.40\%) by 5.1--6.1\,pp.
Scaling baselines further to 0.86B trainable parameters leaves LiLa-WAM-X2 flat at 73.15\% (80.44 / 65.86\%) and degrades GAWM-X2 to 65.19\% (72.86 / 57.52\%), whereas single-IDM \method{} (0.61B trainable) reaches 76.95\% (83.20 / 70.70\%), outperforming LiLa-WAM-X2 by +3.82\,pp and GAWM-X2 by +12.19\,pp.
Fine-tuning the $\sim$3B pretrained $\pi_{0.5}$~\cite{pi2025pi05} on the same 3D re-rendered dataset reaches 68.98 / 58.68 / 63.83\%, putting \method{} ahead by +14.9\,pp.
Against the pretrained leaderboard, 78.73\% exceeds PrismWAM (70.57\%), SWAM (74.83\%), and EWAM (77.12\%), approaches 39k-hour pretrained Phoenix (79.48\%), and trails GE-Act~2.0 (85.01\%).
Additional sensitivity checks on rendering, evaluation loops, and test seeds are reported in Appendix~\ref{app:audit}.

\subsection{Main Results on the LIBERO Family}
\label{sec:res_libero}

\begin{table}[tbp]
  \centering
  \caption{\textbf{LIBERO benchmark family (SR in \%).}
    Tags denote training data: <Std> standard LIBERO (2k demos), <2D> + 2D pixel aug., <Synth> + $\sim$31k rendered DR/relayout/scene demos and text-only paraphrasing; for <Synth> models, Plus, PRO-Pos/Task/Sem, Para/Para$^\dagger$, and LGX$^\dagger$ overlap with synthetic training perturbations.
    SwiftWAM <Synth> uses one fixed checkpoint with uniform canonicalization across all columns; LiLa-WAM trains per-suite models.
    \textbf{Bold} / \underline{underlined}: best / second-best among \emph{From Scratch} models; $^{\star}$: published figures (4-suite $\text{OFT}_m$ for OpenVLA-OFT); $\diamond$: task-code policy (\texttt{n/a} where free text is unsupported). Protocol, hardware, and reproduction details are in Appendix~\ref{app:impl}.}
  \label{tab:libero}
  \footnotesize
  \renewcommand{\arraystretch}{0.90}

  \textbf{(a) Standard LIBERO and Visual Generalization (LIBERO-Plus)}\\[2pt]
  \setlength{\tabcolsep}{10pt}
  \begin{adjustbox}{max width=\linewidth}
  \begin{tabular}{@{}lcc@{}}
    \toprule
    \textbf{Method} & \textbf{Std} & \textbf{Plus} \\
    \midrule
    \multicolumn{3}{@{}l}{\textit{\textbf{Pretrained Models}}} \\
    $\pi_0$ <Std>~\cite{black2024pi0} & 92.1 & 53.6$^{\star}$ \\
    OpenVLA-OFT <Std>~\cite{kim2025oft} & 96.9 & 67.9$^{\star}$ \\
    X-VLA <Std>~\cite{zheng2025xvla} & 97.2 & 69.0 \\
    $\pi_{0.5}$ <Std>~\cite{pi2025pi05} & 97.0 & 85.5 \\
    Rolling-WAM <Std>~\cite{zhou2026rollingwam} & 95.3 & 68.9 \\
    Fast-WAM <2D>~\cite{yuan2026fastwam} & 94.8 & 68.3 \\
    ResWAM <Std>~\cite{fan2026reswam} & 97.7 & 81.2 \\
    LaWAM <Std>~\cite{chen2026lawam} & 98.4 & 75.8 \\
    \addlinespace[2.5pt]
    $\pi_{0.5}$ <Synth>~\cite{pi2025pi05} & 97.6 & 92.5 \\
    \midrule
    \multicolumn{3}{@{}l}{\textit{\textbf{From Scratch}}} \\
    LiLa-WAM <Std>~\cite{yang2026lilawam} & 95.3 & \underline{82.8} \\
    GAWM-S <Std>~\cite{liu2026gawm} & 95.6 & 72.9$^\diamond$ \\
    \oursrow SwiftWAM <Std> & 94.6 & 52.3 \\
    \addlinespace[2.5pt]
    GSR-ParaVLA <2D>~\cite{yin2026gsr} & 86.5 & 63.4 \\
    \oursrow SwiftWAM <2D> & \underline{96.5} & 67.4 \\
    \addlinespace[2.5pt]
    GAWM-S <Synth>~\cite{liu2026gawm} & \textbf{98.6} & \textbf{91.8}$^{\diamond}$ \\
    \oursrow SwiftWAM <Synth> & 96.2 & 81.1 \\
    \oursrow SwiftWAM-Async <Synth> & 95.5 & 80.4 \\
    \bottomrule
  \end{tabular}
  \end{adjustbox}

  \vspace{5pt}
  \textbf{(b) Counterfactual Relayout and Language Paraphrasing}\\[2pt]
  \setlength{\tabcolsep}{4.5pt}
  \begin{adjustbox}{max width=\linewidth}
  \begin{tabular}{@{}lccccccc@{}}
    \toprule
    \textbf{Method} & \textbf{PRO-Obj} & \textbf{PRO-Pos} & \textbf{PRO-Task} & \textbf{PRO-Sem} & \textbf{Para} & \textbf{Para$^\dagger$} & \textbf{LGX$^\dagger$} \\
    \midrule
    \multicolumn{8}{@{}l}{\textit{\textbf{Pretrained Models}}} \\
    $\pi_0$ <Std>~\cite{black2024pi0} & 76.3 & 5.9 & 21.1 & 86.5 & 53.8 & 52.6 & 5.1 \\
    OpenVLA-OFT <Std>~\cite{kim2025oft} & 75.8 & 7.3 & 9.6 & 96.0 & 61.7 & 65.0 & 5.6 \\
    X-VLA <Std>~\cite{zheng2025xvla} & 79.3 & 0.8 & 15.9 & 85.7 & 63.4 & 65.0 & 5.3 \\
    $\pi_{0.5}$ <Std>~\cite{pi2025pi05} & 85.9 & 27.3 & 25.4 & 95.6 & 70.1 & 73.9 & 19.7 \\
    Rolling-WAM <Std>~\cite{zhou2026rollingwam} & 78.3 & 3.8 & 21.9 & 90.9 & 69.7 & 71.5 & 8.3 \\
    Fast-WAM <2D>~\cite{yuan2026fastwam} & 77.1 & 0.5 & 15.0 & 80.3 & 54.0 & 55.4 & 6.8 \\
    ResWAM <Std>~\cite{fan2026reswam} & 81.6 & 3.8 & 24.3 & 97.8 & 78.7 & 79.8 & 10.4 \\
    LaWAM <Std>~\cite{chen2026lawam} & 79.7 & 10.6 & 28.8 & 97.7 & 75.4 & 78.8 & 10.5 \\
    \addlinespace[2.5pt]
    $\pi_{0.5}$ <Synth>~\cite{pi2025pi05} & 82.9 & 68.3 & 62.4 & 97.4 & 95.0 & 97.0 & 71.3 \\
    \midrule
    \multicolumn{8}{@{}l}{\textit{\textbf{From Scratch}}} \\
    LiLa-WAM <Std>~\cite{yang2026lilawam} & 74.7 & 0.1 & 4.9$^\diamond$ & n/a$^\diamond$ & n/a$^\diamond$ & n/a$^\diamond$ & 6.1 \\
    GAWM-S <Std>~\cite{liu2026gawm} & \underline{78.4} & 0.5 & 4.8$^\diamond$ & n/a$^\diamond$ & n/a$^\diamond$ & n/a$^\diamond$ & 7.4 \\
    \oursrow SwiftWAM <Std> & 74.2 & 0.0 & 11.0 & 91.7 & 80.7 & 78.6 & 5.5 \\
    \addlinespace[2.5pt]
    GSR-ParaVLA <2D>~\cite{yin2026gsr} & 70.3 & 0.3 & 19.6 & 85.7 & 70.9 & 72.4 & 4.0 \\
    \oursrow SwiftWAM <2D> & 74.3 & 0.3 & 8.9 & 92.1 & 82.8 & 80.0 & 6.7 \\
    \addlinespace[2.5pt]
    GAWM-S <Synth>~\cite{liu2026gawm} & \textbf{79.0} & \textbf{65.4} & 5.0$^\diamond$ & n/a$^\diamond$ & n/a$^\diamond$ & n/a$^\diamond$ & n/a \\
    \oursrow SwiftWAM <Synth> & 75.2 & \underline{36.5} & \textbf{29.7} & \textbf{94.0} & \underline{95.5} & \underline{94.6} & \textbf{31.5} \\
    \oursrow SwiftWAM-Async <Synth> & 75.1 & 36.0 & \underline{28.7} & \underline{93.1} & \textbf{97.1} & \textbf{94.7} & \underline{31.0} \\
    \bottomrule
  \end{tabular}
  \end{adjustbox}
\end{table}

Table~\ref{tab:libero} summarizes unified-pipeline results across the LIBERO family.
On natural-language paraphrasing without paraphrase augmentation, standard-trained \method{} achieves 80.7\% on official LIBERO-Para (Para$^\dagger$ 78.6\%), surpassing all standard-trained pretrained models in the table (including ResWAM 78.7\%, LaWAM 75.4\%, $\pi_{0.5}$ 70.1\%, Rolling-WAM 69.7\%, and Fast-WAM 54.0\%).
With pure 2D pixel augmentation, \method{} (0.48B trainable) improves to Std 96.5\% and Para 82.8\% / Para$^\dagger$ 80.0\%, beating 12.4B Fast-WAM by +28.8 / +24.6\,pp, Rolling-WAM by +13.1 / +8.5\,pp, Xiaomi-R0 (Para 76.0\%~\cite{kim2026liberopara}), and GSR-ParaVLA~\cite{yin2026gsr} which uses the same frozen Flan-T5-Large, DINOv2, and 2D augmentation.
Attribution in \S\ref{sec:mechanisms} shows this gain comes from the language-blind Flow-IDM bottleneck combined with text CFG rather than frozen T5 alone.

With synthetic DR, relayout, and paraphrase demonstrations, a single checkpoint with uniform canonicalization achieves Std 96.2 / 95.5\%, Plus 81.1 / 80.4\% (matching per-suite LiLa-WAM at 82.8\% and 2.3B ResWAM at 81.2\%, and beating LaWAM, Fast-WAM, Rolling-WAM, X-VLA, and $\text{OFT}_m$), PRO-Pos 36.5 / 36.0\%, PRO-Task 29.7 / 28.7\%, and LGX$^\dagger$ 31.5 / 31.0\%.
On official LIBERO-Para, \methodfast{} reaches 97.1\% (\method{} 95.5\%, Para$^\dagger$ 94.7 / 94.6\%), outperforming paraphrase-augmented CoBoVLA (81.1\%~\cite{cobovla2026}) and $\pi_{0.5}$ fine-tuned on the same synthetic data (95.0\%).
Although heavy synthetic single-arm relayout favors VLM pretraining ($\pi_{0.5}$) or task-code regression (GAWM-S), \method{} is stronger on free-text paraphrasing, bimanual control, and local deployment.

\subsection{Long-Context Memory}
\label{sec:res_mikasa}

\begin{table}[tbp]
  \centering
  \caption{\textbf{Long-context memory extension on MIKASA-Robo-VLA (14 tasks $\times$ 100 episodes, including 5 constructed visible-cue control variants, GAR-Vis).}
    All models share the identical official evaluation seed stream; MME-VLA is reproduced (80k steps, frozen SigLIP, EMA 0.999) on the same openpi stack as $\pi_{0.5}$.
    Hidden/Visible $\approx 0.33$ corresponds to the 1/3 random-choice floor among three candidates.
    The bottom block evaluates WM-side memory ablations under a fixed single head-only IDM (seed counts and implementation details in Appendix~\ref{app:impl}).}
  \label{tab:mikasa}
  \footnotesize
  \setlength{\tabcolsep}{5pt}
  \begin{adjustbox}{max width=\linewidth}
  \begin{tabular}{@{}lccccc@{}}
    \toprule
    \textbf{Method / Variant} & \textbf{GAR-Hid (5)} & \textbf{GAR-Vis (5)} & \textbf{Hid/Vis} & \textbf{RC-Long (3)} & \textbf{All 14 (\%)} \\
    \midrule
    \multicolumn{6}{@{}l}{\textit{\textbf{External Baselines}}} \\
    $\pi_{0.5}$~\cite{pi2025pi05} (no memory) & 14.7 & 55.5 & 0.265 & 18.0 & 30.3 \\
    MME-VLA~\cite{mmevla2026} & 21.0 & 62.6 & 0.335 & 16.3 & 35.1 \\
    \midrule
    \multicolumn{6}{@{}l}{\textit{\textbf{Ours}}} \\
    \oursrow SwiftWAM-Hist (DINOv3-S) & \textbf{66.4} & \textbf{64.9} & \textbf{1.02} & 12.3 & \textbf{51.4} \\
    \oursrow SwiftWAM-Hist (DINOv2-S) & 54.8 & 50.0 & 1.10 & \textbf{20.0} & 44.0 \\
    \midrule
    \multicolumn{6}{@{}l}{\textit{\textbf{Ablations (fixed single head-IDM)}}} \\
    Full History + w/ Far (reference) & 59.7 & 58.7 & 1.02 & 11.7 & 47.0 \\
    w/o Far (+ Full History) & 36.5 & 44.1 & 0.83 & 15.4 & 34.6 \\
    Recent-4 History + Discard Far Cache & 16.2 & 47.8 & 0.34 & 9.0 & 24.9 \\
    Recent-8 History & 25.8 & 53.3 & 0.48 & 12.0 & 32.8 \\
    Non-Rolling / Deterministic (Sync) & 13.5 / 6.5 & 12.0 / 5.9 & 1.12 / 1.10 & 17.2 / 18.3 & 14.6 / 10.5 \\
    \bottomrule
  \end{tabular}
  \end{adjustbox}
\end{table}

Without adding any external memory module, replacing the short history window with pooled full-episode history transfers \method{}-Hist directly to partially observable memory tasks.
In Table~\ref{tab:mikasa}, a 55.8M-WM \method{}-Hist (DINOv3-S) reaches 66.4\% on hidden-cue tasks (GAR-Hid; All-14 51.4\%, Hidden/Visible ratio 1.02) in MIKASA-Robo-VLA~\cite{cherepanov2026mikasavla}, exceeding memory-free $\pi_{0.5}$ (14.7\%) and reproduced memory-augmented MME-VLA~\cite{mmevla2026} (21.0\%, Hid/Vis $0.335 \approx 1/3$ chance floor) by +45.4\,pp.
Switching to DINOv2-S preserves strong memory performance (Table~\ref{tab:mikasa}, Appendix~\ref{app:audit}).

Controlled WM-side ablations in the lower block of Table~\ref{tab:mikasa} (sharing one fixed single-seed head-only IDM) point to three factors:
(i)~Far-slot cache: even with full-episode history, removing far slots drops GAR-Hid from 59.7\% to 36.5\%, while dropping full history and discarding far caches each step collapses it to 16.2\%;
(ii)~Full-episode history: recent-8 history cannot substitute for full-episode history (25.8\% vs.\ 59.7\% GAR-Hid);
(iii)~Rolling denoising: running the same weights synchronously drops All-14 to 14.6\%, and deterministic synchronous inference falls to 10.5\%.

\subsection{Real-Robot Deployment}
\label{sec:real_robot}

\begin{figure}[t]
  \centering
  \includegraphics[width=\linewidth]{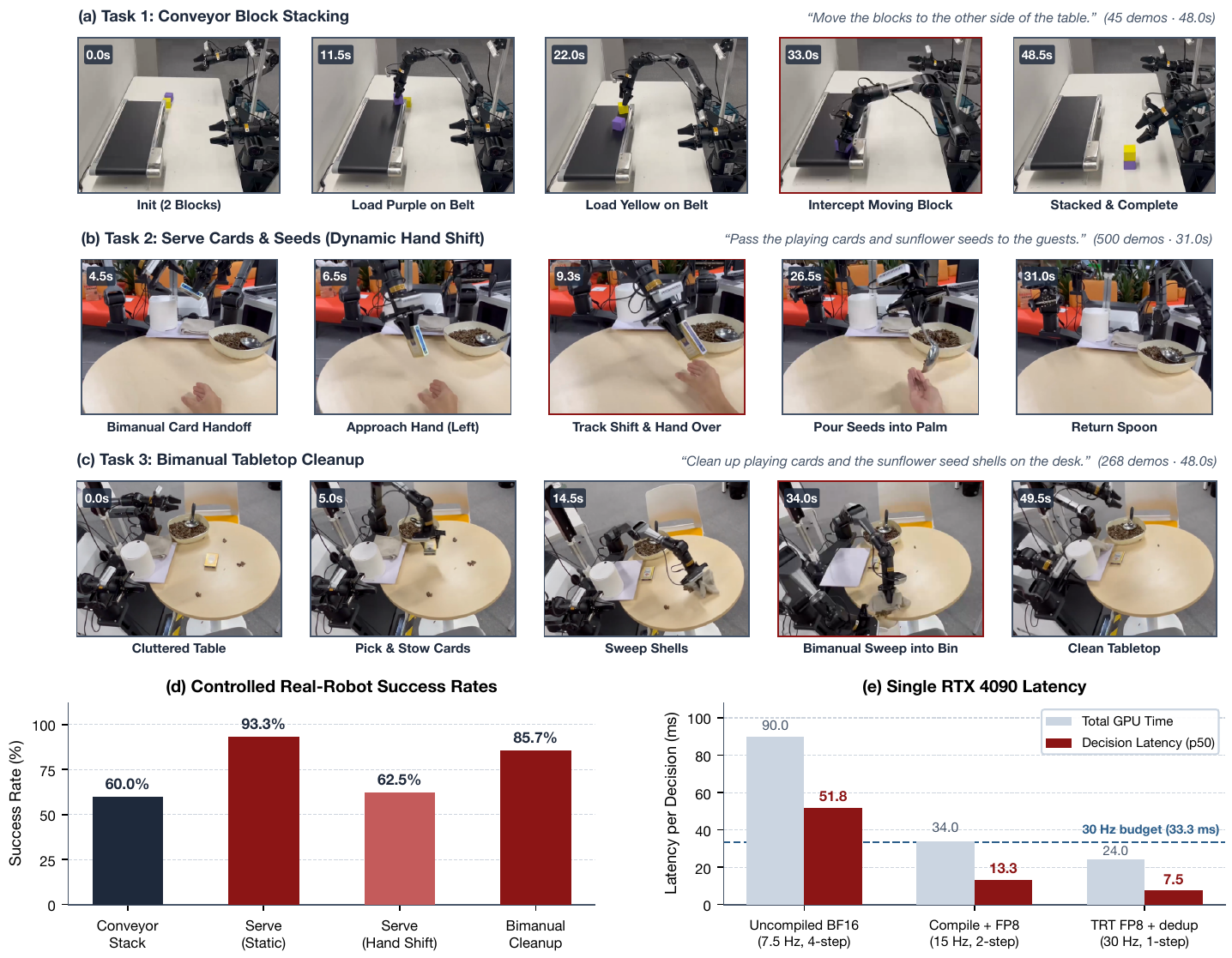}
  \caption{\textbf{Real-robot deployment on COBOT MAGIC with a single RTX 4090.}
    (a--c)~Tightly cropped rollouts across three multi-stage tasks with relative timestamps from motion onset.
    (d)~Controlled real-robot success rates (evaluated over 7--32 trials per setting; 69 total), including dynamic hand-shift tracking.
    (e)~Single RTX 4090 latency from uncompiled 7.5\,Hz to TensorRT FP8 30\,Hz.}
  \label{fig:real_robot}
\end{figure}

We deploy \methodfast{} on a bimanual COBOT MAGIC robot (dual 6-DoF Piper arms with grippers, 30\,Hz commands with 120\,Hz linear interpolation, three phase-locked RealSense D435 cameras) using a single 24\,GB RTX 4090.
In contrast, 12.4B video WAMs require $\sim$25\,GB for BF16 weights alone and do not fit directly in 24\,GB VRAM.
As shown in Table~\ref{tab:efficiency} and Figure~\ref{fig:real_robot}(e), uncompiled PyTorch runs at 7.5\,Hz (4-step execution, 51.8\,ms decision / 90.0\,ms total GPU), and FP8 quantization with \texttt{torch.compile} and CUDA Graphs reaches 15\,Hz (2-step execution, 13.3\,ms decision).
TensorRT FP8 with cross-step deduplication further lowers asynchronous WM updates to 19.4\,ms, IDM server reply to 4.6\,ms, and end-to-end request latency to 7.5\,ms (p95 8.7\,ms, native 30\,Hz 1-step execution), cutting step-to-step action reversal rates from 10.8\%/3.9\% to 4.7\%/0.6\%.

We evaluate three multi-stage real-world manipulation tasks trained completely from scratch across 69 controlled trials (Figure~\ref{fig:real_robot}; per-task training and inference settings in Appendix~\ref{app:impl}):
(1)~\textbf{Conveyor Block Stacking} (\emph{``Move the blocks to the other side of the table.''}, 45 demonstrations, $\sim$48\,s active rollout): the far arm loads two blocks onto a moving conveyor belt and the near arm intercepts and stacks them on the opposite side, achieving 60.0\% (9/15) from only 45 demonstrations.
(2)~\textbf{Serve Cards and Seeds} (\emph{``Pass the playing cards and sunflower seeds to the guests.''}, 500 demonstrations, $\sim$31\,s): the robot grasps playing cards for handover and then scoops and pours sunflower seeds into the guest's palm, reaching 93.3\% (14/15) under static hand placement and 62.5\% (20/32) under dynamic hand shifts where the guest moves their hand laterally during handover.
(3)~\textbf{Bimanual Tabletop Cleanup} (\emph{``Clean up playing cards and the sunflower seed shells on the desk.''}, 261 demonstrations, $\sim$47\,s): the robot stows playing cards, sweeps scattered shells into a pile with a cloth, coordinates both arms to hold the trash bin flush against the table edge while sweeping the shells into it, and returns both tools, achieving 85.7\% (6/7).

\section{Scaling, Ablations, and Efficiency Studies}
\label{sec:analysis}

\subsection{Capacity Scaling and Task Difficulty}
\label{sec:capacity}

We conduct capacity sweeps on RoboTwin~2.0 (3D re-rendered, all 50 Easy + Hard tasks) to examine how small a world-action model can be while still solving diverse manipulation tasks.
Every RoboTwin WM size uses the same two-stage recipe and fixed training budget (140k steps $\times$ batch 64 = 8.96M samples) without per-size hyperparameter tuning (protocol and hardware details in Appendix~\ref{app:impl}).

\begin{figure}[t]
  \centering
  \includegraphics[width=\linewidth]{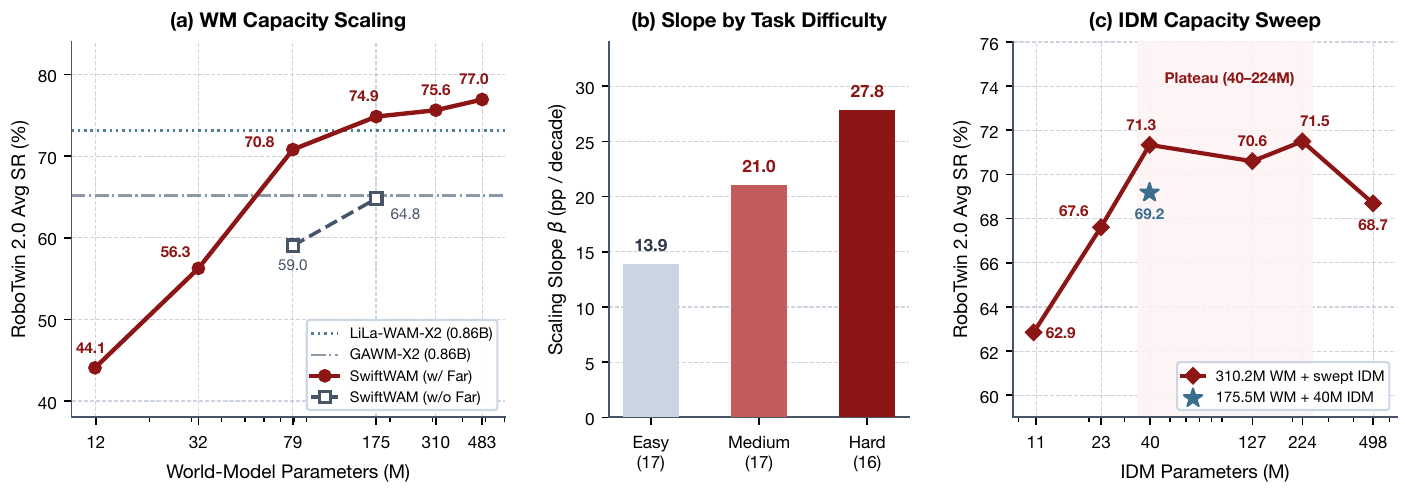}
  \caption{\textbf{Capacity scaling, task difficulty, and IDM sizing on RoboTwin~2.0.}
    (a)~WM parameter sweep under a fixed 127M IDM comparing SwiftWAM with and without far slots against scaled baselines.
    (b)~Mean per-task scaling slopes $\beta_t$ across easy, medium, and hard task groups defined by 36-method leaderboard difficulty.
    (c)~Matched-environment IDM sweep on a fixed 310.2M WM (plus 175.5M WM + 40M IDM).}
  \label{fig:cap_sweep}
\end{figure}

\paragraph{\textbf{WM Scaling and Far Slots.}}
Holding the single 127M wrist IDM fixed, shrinking the \method{} WM from 483.0M across five smaller sizes yields a smooth RoboTwin~2.0 Avg curve (Figure~\ref{fig:cap_sweep}a): 44.07\% (11.9M) $\to$ 56.26\% (32.0M) $\to$ 70.82\% (79.0M) $\to$ 74.86\% (175.5M) $\to$ 75.64\% (310.2M) $\to$ 76.95\% (483.0M).
Returns flatten above $\sim$175M under this IDM; additional checks confirm that doubling training steps or further scaling the backbone stays flat (Appendix~\ref{app:ablations}).
Matched scaling of external baselines yields no gain: LiLa-WAM stays flat across 173M $\to$ 0.48B $\to$ 0.86B (72.55 $\to$ 72.45 $\to$ 73.15\%), and GAWM drops from 71.45\% (55M) to 65.19\% (0.86B), whereas \method{} gains +6.20\,pp from 79M to 483M and outperforms LiLa-WAM at matched scale.

Removing far-horizon slots sharply shifts the curve downward: near-only models reach only 59.03\% at 79.0M and 64.81\% at 175.5M.
The 79.0M \method{} with far slots outperforms the 175.5M near-only model by +6.01\,pp at less than half the size.

\paragraph{\textbf{Task Difficulty Scaling.}}
We measure per-task scaling slopes $\beta_t$ (pp per $\log_{10}$ WM parameter decade) against two difficulty indices (Appendix~\ref{app:impl}).
An offline index built from five demonstration statistics (length, gripper phases, bimanual overlap, linear dynamics residual, and dispersion) shows no correlation with scaling slope ($\rho{=}+0.02$, $p{=}.89$; Hard vs.\ Easy splits are likewise flat).
In contrast, average task difficulty across 36 external leaderboard methods correlates strongly with capacity demand ($\rho{=}+0.60$, $p{<}.001$), with mean slopes rising across easy, medium, and hard task groups from 13.9 to 21.0 and 27.8\,pp/decade (Figure~\ref{fig:cap_sweep}b; subject to ceiling effects on easy tasks).
Thus, simple trajectory statistics fail to predict WM capacity demand.

\paragraph{\textbf{IDM Sizing.}}
We sweep IDM size from 10.7M to 498.1M on the fixed 310.2M WM within a matched training environment (Appendix~\ref{app:impl}), obtaining 62.85 / 67.61 / 71.34 / 70.60 / 71.50 / 68.69\% Avg across six tiers (Figure~\ref{fig:cap_sweep}c).
Compared against the matched 127.0M IDM (70.60\%), performance drops sharply below 40M, plateaus across 39.7M--223.5M, and even slightly degrades at 498.1M, showing that the default 127M IDM is not under-sized.
Pairing the smaller 175.5M WM with the 39.7M IDM (215.2M trainable total) reaches 69.18\%.

\subsection{Far-Slot Ablations}
\label{sec:far_ablation}

\begin{figure}[t]
  \centering
  \includegraphics[width=\linewidth]{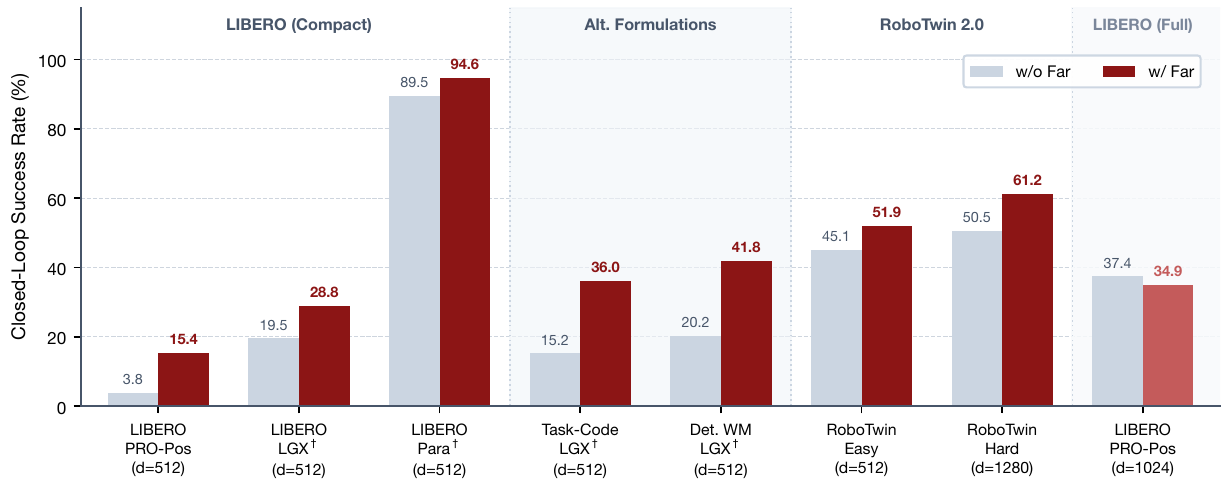}
  \caption{\textbf{Controlled far-slot ablations across scales, conditioning forms, and benchmarks.}
    Closed-loop success rates comparing matched models trained with (\emph{w/ Far}) and without (\emph{w/o Far}) sparse far-horizon slots under identical architectures, data, and IDMs (full numbers and statistical tests in Table~\ref{tab:far_ablation}, Appendix~\ref{app:ablations}).}
  \label{fig:far_bars}
\end{figure}

Figure~\ref{fig:far_bars} compares matched models with and without sparse far slots under identical architectures, data, and IDMs (full numbers and permutation tests in Table~\ref{tab:far_ablation}, Appendix~\ref{app:ablations}).
At compact scale (LIBERO $d{=}512$), far slots consistently improve condition-following OOD suites (PRO-Pos +11.5\,pp, LGX$^\dagger$ +9.4\,pp, multi-init Para$^\dagger$ +5.2\,pp, Plus +3.1\,pp), and these gains persist under task-code conditioning (+20.8\,pp) and deterministic regression (+21.7 / +17.0\,pp).
On RoboTwin~2.0, far slots add +6.8 to +10.9\,pp.

At LIBERO's largest scale ($d{=}1024$ with multi-instruction relayout data), marginal far-slot gains saturate.
Near-slot linear probes at episode start ($d{=}0$) explain why: at $d{=}512$, far slots lift near-slot instruction AUC by +0.092 (from .588), whereas at $d{=}1024$ the near-only backbone already reaches .737, consistent with \S\ref{sec:capacity} where far slots substitute for backbone capacity in compact regimes.

\subsection{Plan Bottleneck and Mechanism Analysis}
\label{sec:mechanisms}

\begin{figure}[t]
  \centering
  \includegraphics[width=\linewidth]{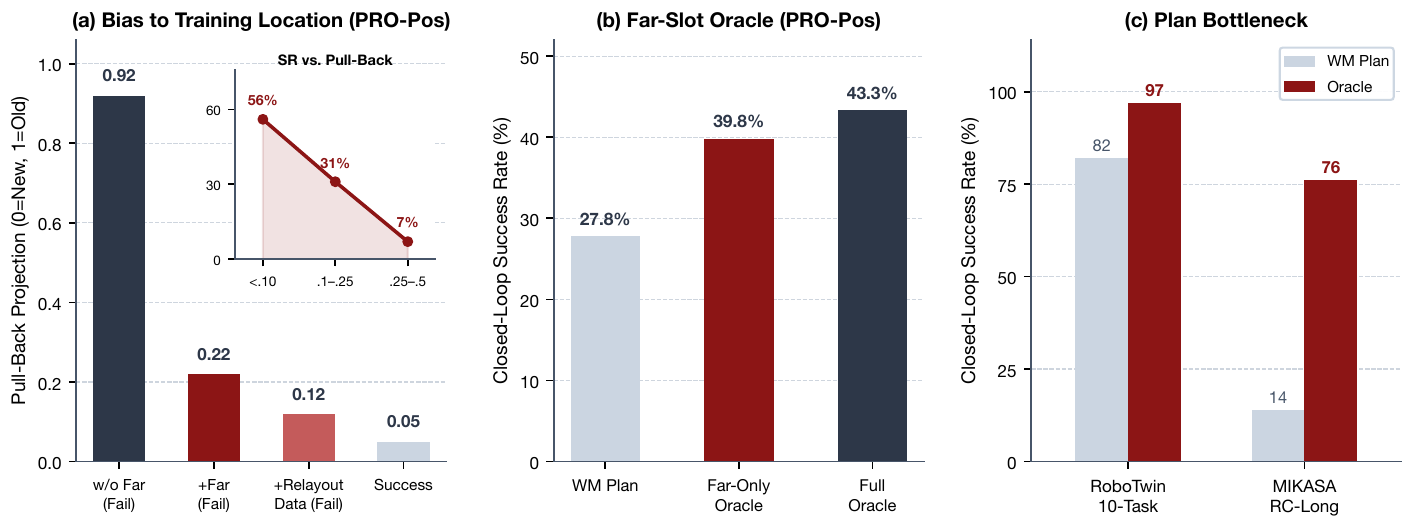}
  \caption{\textbf{Trajectory bias toward training locations and the visual planning bottleneck.}
    (a)~Mean pull-back projection onto the new-to-old target vector on PRO-Pos relayout failures, measuring trajectory bias toward the training location (inset: success vs.\ pull-back bin).
    (b)~Test-time expert-frame oracle substitution on PRO-Pos comparing far-only and full oracles.
    (c)~Closed-loop headroom from expert-frame oracle plans over learned WM plans across benchmarks.}
  \label{fig:mechanisms}
\end{figure}

Figure~\ref{fig:mechanisms} (full numerical breakdown in Table~\ref{tab:mechanisms}, Appendix~\ref{app:ablations}) analyzes how far slots act and where closed-loop errors arise.
Far slots contribute through both training shaping ($\sim$2/3) and test-time guidance ($\sim$1/3), and rolling inference helps only when far slots are present (Table~\ref{tab:mechanisms}).
On relayout failures (PRO-Pos, Figure~\ref{fig:mechanisms}a--b), near-only trajectories pull back toward the training target location, and supplying ground-truth frames only to the far slots at test time closes 77\% of the oracle gap (Figure~\ref{fig:mechanisms}b).

Expert-frame oracles (Figure~\ref{fig:mechanisms}c) show that visual planning is the main bottleneck rather than execution: oracle plans add +14.1 to +62.0\,pp across benchmarks, whereas enlarging or self-training the IDM shifts performance by only $-$5.1 to +1.5\,pp.
On language generalization, routing instructions via a task-code classifier drops $-$7.2\,pp on Para$^\dagger$ (95.4 $\to$ 88.2\%), and three controls rule out the frozen language encoder as the sole explanation: models using a much larger frozen UMT5-XXL (Fast-WAM 54.0\%, Rolling-WAM 69.7\%), the identical Flan-T5-Large (GSR-ParaVLA), or direct action BC ($\sim$63\%) all trail \method{} substantially, confirming that coupling WM text CFG with the language-blind IDM bottleneck drives paraphrase robustness.
Although prediction surprise distinguishes failing from successful episodes (97\% vs.\ 74\% success), surprise-triggered replanning yields no gain (Table~\ref{tab:mechanisms}).

\subsection{System Ablations}
\label{sec:ablations}

\begin{table}[tbp]
  \centering
  \caption{\textbf{Core system design ablations (SR in \%).}
    Paired differences (Variant $-$ Base) over matched instances; ``RoboTwin subset'' denotes a 50-task evaluation subset, and $K$-sample noise averaging ($K{=}3,8$) adds only $+0.5/+0.7$\,pp over 1-IDM. Additional ablations appear in Appendix~\ref{app:ablations}.}
  \label{tab:ablations}
  \footnotesize
  \setlength{\tabcolsep}{6pt}
  \begin{adjustbox}{max width=\linewidth}
  \begin{tabular}{@{}llccc@{}}
    \toprule
    \textbf{Ablation (Variant vs.\ Base)} & \textbf{Benchmark / Metric} & \textbf{Base} & \textbf{Variant} & \textbf{$\Delta$ (pp)} \\
    \midrule
    \multicolumn{5}{@{}l}{\textit{\textbf{Frozen Visual Encoders}}} \\
    \oursrow DINOv2-S vs.\ DINOv3-S & RoboTwin Official (Avg / Hard) & 74.8 / 65.4 & \textbf{78.7 / 72.1} & \textbf{+3.9 / +6.7} \\
    V-JEPA 2.1 vs.\ DINOv3-S & RoboTwin subset (Easy / Hard / Avg) & 84.5 / 69.5 / 77.0 & 79.8 / 69.7 / 74.8 & $-$4.7 / +0.2 / $-$2.2 \\
    DINOv2-S vs.\ DINOv3-S & LIBERO (Std / Plus / Pos) & 94.8 / 50.9 / 0.7 & 94.6 / 52.3 / 0.0 & $-$0.2 / +1.4 / $-$0.7 \\
    \midrule
    \multicolumn{5}{@{}l}{\textit{\textbf{Core Conditioning, IDM Variance, and Feature Canonicalization}}} \\
    CFG 1 vs.\ CFG 3 & RoboTwin subset & 77.4 & 75.9 & $-$1.5 \\
    CFG 2 vs.\ CFG 3 & RoboTwin subset & 77.5 & 76.2 & $-$1.3 \\
    3-seed IDM ens.\ vs.\ 1-IDM & RoboTwin subset & 74.3 & \textbf{78.1} & \textbf{+3.7} \\
    Feature canonicalization & LIBERO Plus (2D) & 63.1 & \textbf{67.4} & \textbf{+4.3} \\
    Feature canonicalization & LIBERO Plus (Synth) & 72.6 & \textbf{81.1} & \textbf{+8.5} \\
    \bottomrule
  \end{tabular}
  \end{adjustbox}
\end{table}

Table~\ref{tab:ablations} summarizes core system ablations (additional design choices, delay/TE, streaming KV, and 2D augmentation ablations are detailed in Appendix~\ref{app:ablations}):
(1)~Visual Encoders: frozen encoder choice is task-dependent: DINOv2-S outperforms DINOv3-S on RoboTwin (+3.9\,pp official, +6.7\,pp Hard) while matching it on standard LIBERO, and V-JEPA~2.1 gives no net gain ($-$2.2\,pp).
(2)~Core Components: \texttt{CFG=3} outperforms \texttt{CFG=1/2} in simulation; 3-seed IDM ensembling reduces cross-model variance rather than sampling noise (Table~\ref{tab:ablations}); and feature canonicalization improves LIBERO-Plus by +4.3\,pp (2D) and +8.5\,pp (synthetic).

\subsection{Deployment Efficiency}
\label{sec:efficiency}

\begin{table}[tbp]
  \centering
  \caption{\textbf{Inference latency ($B{=}1$, p50 ms) and deployed parameter counts on idle B20Z and RTX 4090 GPUs.}
    ``Decision'' is frame-to-action latency (client request p50 on RTX 4090), and ``Per Step'' divides total per-decision GPU compute by executed steps per call; uncompiled timings and module breakdowns appear in Appendix~\ref{app:impl}.}
  \label{tab:efficiency}
  \footnotesize
  \setlength{\tabcolsep}{6pt}
  \begin{adjustbox}{max width=\linewidth}
  \begin{tabular}{@{}lcccc@{}}
    \toprule
    \textbf{Method} & \textbf{Total (Tr.)} & \textbf{Exec / Freq} & \textbf{Decision (ms)} & \textbf{Per Step (ms)} \\
    \midrule
    \multicolumn{5}{@{}l}{\textit{\textbf{RoboTwin 2.0 (B20Z, Batch=1, CFG=3)}}} \\
    \oursrow SwiftWAM (Sync, compiled) & 1.23B (864M) & 2 & 50.7 & 25.4 \\
    \oursrow SwiftWAM-Async (DINOv3 / DINOv2, compiled) & 1.23B (864M) & 2 & 37.5 / 36.7 & 25.7 / 25.3 \\
    GAWM-S~\cite{liu2026gawm} (official) & 0.1B (77M) & 16 & \textbf{18.0} & \textbf{1.1} \\
    LiLa-WAM~\cite{yang2026lilawam} (official) & 0.5B (0.2B) & 16 & 83.4 & 5.2 \\
    \midrule
    \multicolumn{5}{@{}l}{\textit{\textbf{LIBERO (B20Z, Batch=1, CFG=3)}}} \\
    \oursrow SwiftWAM (Sync, compiled) & 0.85B (484M) & 2 & 56.1 & 28.0 \\
    \oursrow SwiftWAM-Async (compiled) & 0.85B (484M) & 2 & \textbf{42.9} & 26.8 \\
    $\pi_{0.5}$~\cite{pi2025pi05} (official) & $\sim$3B & 5 & 46.9 & 9.4 \\
    Fast-WAM~\cite{yuan2026fastwam} (official, compiled) & 12.4B & 10 & 89.5 & \textbf{9.0} \\
    LiLa-WAM / Rolling-WAM & 0.5B / 12.4B & 6 / 16 & 81.4 / 145.4 & 13.6 / 9.1 \\
    \midrule
    \multicolumn{5}{@{}l}{\textit{\textbf{Real Robot (RTX 4090, Batch=1, CFG=1)}}} \\
    SwiftWAM-Async (3-IDM, Uncompiled BF16) & 0.89B (864M) & 4-step (7.5\,Hz) & 51.8 & 22.5 \\
    \oursrow SwiftWAM-Async (1-IDM, compile+Graph FP8) & 0.63B (610M) & 2-step (15\,Hz) & 13.3 & 17.0 \\
    \oursrow SwiftWAM-Async (1-IDM, TRT FP8+dedup) & 0.63B (610M) & 1-step (30\,Hz) & \textbf{7.5} & 24.0 \\
    \bottomrule
  \end{tabular}
  \end{adjustbox}
\end{table}

Table~\ref{tab:efficiency} reports inference latency on an idle B20Z ($B{=}1$, p50) and RTX 4090 alongside parameter counts, with each baseline timed under its fastest official inference mode (compiled for Fast-WAM and XLA-JIT for $\pi_{0.5}$).
Even without compilation, \methodfast{} (63.2\,ms on RoboTwin, 73.1\,ms on LIBERO) runs faster than LiLa-WAM (81.4--83.4\,ms), compiled Fast-WAM (89.5\,ms), and Rolling-WAM (145.4\,ms); enabling \texttt{torch.compile} further reduces latency to 36.7--37.5\,ms on RoboTwin and 42.9\,ms on LIBERO, comparable to $\pi_{0.5}$ (46.9\,ms).
On a single RTX 4090, the 0.63B \methodfast{} reaches 13.3\,ms (15\,Hz) and 7.5\,ms (30\,Hz) with FP8 and TensorRT.
Higher amortized per-step compute in simulation (25--29 vs.\ 1--14\,ms/step for long-chunk baselines) reflects our choice of short 2-step replanning for reactive closed-loop control.

\section{Conclusion}
\label{sec:conclusion}

We introduced \method{} and its asynchronous variant \methodfast{}, a minimal rolling multi-horizon latent world-action model trained from scratch on frozen compact visual features.
Combining 1-NFE rolling prediction over near-term and sparse far-horizon slots, a language-blind wrist Flow-IDM bottleneck, and optional feature canonicalization and full-episode history, a single framework achieves strong results across different benchmarks: 78.73\% average on RoboTwin~2.0 official C2R, 80.7\% zero-augmentation and 97.1\% synthetic-data accuracy on LIBERO-Para, and 66.4\% on hidden-cue memory (MIKASA).
Scaling studies show that supervising horizons rich in conditioning information substantially reduces the required model size.
The 0.63B \methodfast{} runs closed-loop at up to 30\,Hz (7.5\,ms) on a single RTX 4090, and its action-free design supports scaling to large-scale unlabeled video pretraining.

\clearpage
\bibliographystyle{plainnat}
\setlength{\bibhang}{0pt}
\setlength{\bibindent}{0pt}
\bibliography{references}

\clearpage
\appendix
{
  \centering
  \textbf{\Large \method{}: Rolling Multi-Horizon Latent World-Action\\
    Models from Scratch for Real-Time Manipulation}
  \vspace{5pt}
  {\Large Appendix}
  \par
}
\section{Implementation Details and Evaluation Protocols}
\label{app:impl}

\paragraph{\textbf{Hyperparameters and Pooling.}}
All three benchmark families share the same frozen feature extraction pipeline (averaging patch features from layers 3, 6, 9, and 12 of frozen DINOv2-S or DINOv3-S into $16{\times}16{\times}384$ spatial grids, and encoding language with frozen Flan-T5-Large encoder, 341M) and unified flow-matching hyperparameters: WM global batch size 64 (IDM batch size 256), recent history window $H{=}4$, rolling probability $p_{\text{roll}}{=}0.5$, noise shift $\alpha{=}13$ (with $p_{\text{uni}}{=}0.3$ unshifted uniform draws for synchronous samples), horizon loss weighting $w_j \propto \max(k_j,1)^{0.5}$, relative Gaussian text-embedding noise $\sigma_{\text{txt}}{=}0.3$, and near-term action window $H_{\text{IDM}}{=}8$.
When built-in feature canonicalization is enabled, all target slots (including $t{+}0$) use clean-rendered features as targets; the Flow-IDM trains with a 30\% uniform / 70\% shifted ($\alpha{=}3$) flow-time schedule and samples with 2 Euler steps at inference.

For the long-context variant (\method{}-Hist), the history pooling operator $\mathrm{Pool}(\mathbf{z}_{0:t})$ uniformly samples up to 64 past frames from $[0, t{-}K]$ of the current episode (always retaining frame 0) and applies $4{\times}4$ spatial average pooling to each $16{\times}16$ patch grid to produce 16 tokens per frame (at most 1,024 history tokens, each tagged with elapsed time).
At test time, the first episode step initializes the clean-estimate cache from noise via 4-step synchronous Euler integration, followed by 1-NFE rolling updates (on RoboTwin Stage~1 with $M{=}13, \alpha{=}13$, $\tau_0^{\text{start}}{\approx}0.48$ and all far slots $\tau_j^{\text{start}}{\le}0.033$; Stage~2 with the $t{+}0$ canonicalization slot has $M{=}14$, $\tau_0^{\text{start}}{=}0.50$, $\tau_1^{\text{start}}{\approx}0.32$, and far slots $\le 0.030$).

Simulation evaluations execute the first 2 actions per decision (\texttt{exec=2}) with a 3-seed IDM ensemble to reduce cross-seed variance (with temporal ensembling on RoboTwin and latest-chunk execution on LIBERO); single-GPU real-robot deployment uses a single IDM, precomputed text embeddings, \texttt{CFG=1}, FP8 quantization, \texttt{torch.compile} with CUDA Graphs, and TensorRT FP8 with cross-step deduplication (\texttt{dedup}) to run at 15--30\,Hz.
On idle B20Z without compilation, \method{} Sync / Async run in 90.3 / 63.2\,ms on RoboTwin and 92.5 / 73.1\,ms on LIBERO (Fast-WAM uncompiled: 444.4\,ms); on RTX 4090, the asynchronous WM step accelerates from 40.4\,ms (uncompiled) to 25.8\,ms (\texttt{torch.compile}) and 19.4\,ms (TensorRT+dedup).

For the real-robot tasks in \S\ref{sec:real_robot}, Conveyor Block Stacking (45 demonstrations, 20k steps) deploys the compiled BF16 3-IDM \methodfast{} with 4-step RTC, \texttt{CFG=3}, and light TE (0.01), whereas Serve Cards and Seeds (500 demonstrations) and Bimanual Tabletop Cleanup (261 demonstrations, 100k WM/IDM steps each) deploy the 0.63B single-IDM FP8 \methodfast{} with 2-step RTC (prefix 1), \texttt{CFG=1}, light TE (0.01), and 120\,Hz (4$\times$) interpolation on a single RTX 4090.
Stage~2 on LIBERO adds a motion-weighted loss (a 3-seed ablation removing it drops LGX$^\dagger$ by $-$2.42\,pp), which is omitted on RoboTwin and MIKASA.
Module-level hyperparameters and parameter breakdowns are summarized in Table~\ref{tab:app_hparams}.

\begin{table}[htbp]
  \centering
  \caption{\textbf{Architecture hyperparameters and module-level parameter breakdown across benchmarks.}}
  \label{tab:app_hparams}
  \footnotesize
  \setlength{\tabcolsep}{4.5pt}
  \begin{adjustbox}{max width=\linewidth}
  \begin{tabular}{@{}lcccc@{}}
    \toprule
    \textbf{Setting} & \textbf{WM ($d$/depth/heads, $M$)} & \textbf{Future Slots $\mathcal{S}$} & \textbf{Flow-IDM ($d$/depth)} & \textbf{Params: Total (Trainable)} \\
    \midrule
    RoboTwin (Sim 3-IDM) & 1280 / 12 / 20, $M{=}13$ & $\{1..8,16,24,32,48,64\}$ & 768 / 6 ($\times$3) & 1.23B (864M = 483M WM + 3$\times$127M) \\
    COBOT MAGIC (4090) & 1280 / 12 / 20, $M{=}13$ & $\{1..8,16,24,32,48,64\}$ & 768 / 6 ($\times$1) & 0.63B (610M = 483M WM + 127M; offl.\ T5) \\
    LIBERO Family & 1024 / 12 / 16, $M{=}11$ & $\{1..8,16,24,32\}$ & 512 / 4 ($\times$3) & 0.85B (484M = 310M WM + 3$\times$39.5M + 55M canon) \\
    MIKASA (\method{}-Hist) & Compact WM (55.8M) & Full-ep.\ hist + far slots & 512 / 4 ($\times$3) & 0.54B (174M = 55.8M WM + 3$\times$39.5M) \\
    \bottomrule
  \end{tabular}
  \end{adjustbox}
\end{table}

\paragraph{\textbf{Statistics and Capacity Sweeps.}}
All paired internal comparisons use two-sided task-cluster sign-flip permutation tests (10,000 resamples) and 95\% cluster bootstrap confidence intervals.
Training seed counts across tables are: 3 seeds for the MIKASA ablation base, 2 seeds for \method{}-Hist, and 1 seed for the DINOv2-S MIKASA control; 2--3 seeds for LIBERO $d{=}512$ ablations; and 1 seed for the full-scale RoboTwin and LIBERO main-table models (empirical cross-seed variation is approximately $\pm$3.5\,pp on 50-task RoboTwin and $\pm$10\,pp on 14-task MIKASA).

In the RoboTwin~2.0 capacity sweeps (\S\ref{sec:capacity}), every world-model size uses the same fixed training budget (140k steps $\times$ batch 64 = 8.96M samples) and the same single-IDM checkpoint without per-size hyperparameter tuning:

(i)~Performance comes within 2.1\,pp of the 483M model at 175.5M (1.3\,pp at 310.2M), with 40 of 50 tasks already within 5\,pp at 175.5M; the 79.0M far-slot model beats the 175.5M near-only model by +6.01\,pp ($p{=}.0002$), the 0.44B model leads matched 0.48B LiLa-WAM-X by +3.78\,pp ($p{=}.07$), and single-IDM 0.61B \method{} outperforms 0.86B LiLa-WAM-X2 by +3.82\,pp ($p{=}.040$) and 0.86B GAWM-X2 by +12.19\,pp ($p{<}.0001$).

(ii)~The offline 50-task trajectory difficulty index is the first standardized principal component (explaining 44.5\% of variance) of five demonstration statistics: median episode length (loading +0.568), bimanual gripper-phase transitions (+0.589), fraction of simultaneous bimanual motion (+0.231), held-out 8-step ridge-regression residual on frozen visual features ($-$0.205), and time-normalized pairwise demonstration dispersion ($-$0.485); its hardest-minus-easiest group slope gap is $-$0.11\,pp/decade ($p{=}.975$), and the Hard vs.\ Easy slope gap is +1.16\,pp/decade ($p{=}.354$), whereas average task difficulty across 36 external leaderboard methods correlates strongly with scaling slope (Spearman $\rho{=}+0.601$, Holm-adjusted $p{=}.0002$).

(iii)~To ensure matched comparisons across all six IDM sizes (10.7M--498.1M), all IDMs in Figure~\ref{fig:cap_sweep}(c) are retrained from scratch within the same training environment (the retrained 127M baseline scores 70.60\% on the 310.2M WM, whereas Figure~\ref{fig:cap_sweep}(a) uses the main 127M weights at 75.64\%, so each curve is read within its own matched cohort); within this sweep, performance drops sharply below 40M, plateaus across 39.7M--223.5M, and slightly decreases by $-$2.02\,pp at 498.1M.

\paragraph{\textbf{Simulators, Hardware, and Baselines.}}
Simulator-version (\texttt{mujoco 3.3.2} vs.\ \texttt{2.3.7}: \method{} $-$0.25\,pp, $p{=}.77$; \methodfast{} $-$0.35\,pp, $p{=}.74$) and renderer (\texttt{OSMesa} vs.\ \texttt{EGL}: $-$0.90\,pp, $p{=}.115$) checks on standard LIBERO show no significant discrepancy.

On RoboTwin~2.0, all six main \method{} rows use frozen DINOv2-S; in the main 3D rows, Sync vs.\ Async differs by $-$0.09\,pp ($p{=}.80$), and \method{} leads unscaled LiLa-WAM and GAWM-S by +6.15/+6.28\,pp ($p{=}.004$) and +6.22/+6.11\,pp ($p{\le}.001$).
ResWAM and LaWAM release only mixed-protocol RoboTwin weights and are omitted from Table~\ref{tab:robotwin}.
The bottom full-parameter alignment block of Table~\ref{tab:robotwin} and all capacity-sweep runs in \S\ref{sec:capacity} are evaluated under identical protocols on RTX 5880 Ada GPUs, while the remaining main-table rows are evaluated on B20Z GPUs; all parameter-alignment and scaling comparisons are made within matched hardware.
Before 3D fine-tuning, the official $\pi_{0.5}$ checkpoint matches its leaderboard reference on a 10-task clean subset (65.10\% vs.\ 63.05\%).

On LIBERO, the synthetic-data \method{} rows in Table~\ref{tab:libero} use a single fixed checkpoint with feature canonicalization enabled across all columns (disabling canonicalization at test time raises LGX$^\dagger$ to 40.1\% and PRO-Pos to 37.3\% while lowering LIBERO-Plus to 72.6\%).

External baseline details are as follows:

(1)~Standard-data GAWM-S is our reproduction on the 2,000 standard demonstrations (SwiftWAM trains on the 1,800-demo split, 45 per task) (the official Extended-6.6k weights yield Std 96.4\% / Plus 70.1\%$^\diamond$ / PRO-Obj 76.6\% / PRO-Pos 1.9\% / PRO-Task 2.6\%$^\diamond$ / LGX$^\dagger$ 7.1\%); synthetic-data GAWM-S is evaluated on RTX 5880 Ada, with LGX$^\dagger$ marked \texttt{n/a} due to non-reproducible contact-dynamics scene regeneration across CPU architectures.

(2)~GSR-ParaVLA reproduces Std-Goal at 85.6\% (official script 88.0\% vs.\ 92\% reported; published Para 72.5\%).

(3)~Full LIBERO-Plus self-evaluations of $\pi_0$ and OpenVLA-OFT reach 69.59\% and 70.29\%; because the gap between our $\pi_0$ evaluation and the published 53.6\% concentrates in camera and robot initial-state dimensions without fully disclosed inference settings, Table~\ref{tab:libero} reports the published figures ($\pi_0$ 53.6\%$^\star$ and unified-weight 4-suite $\text{OFT}_m$ 67.9\%$^\star$).

(4)~Two baselines whose reproductions fell short of their published Standard LIBERO scores are omitted from Table~\ref{tab:libero} for fairness: synthetic-data LiLa-WAM (Std 92.25\%, Object 80.0\%; Plus 86.2\% / PRO-Obj 69.6\% / PRO-Pos 34.9\% / PRO-Task 6.3\%$^\diamond$ / LGX$^\dagger$ 47.8\%) and ThinkWAM (Std 92.75\% vs.\ 95.7\% published).

\section{Additional Ablations and Scaling Studies}
\label{app:ablations}

\paragraph{\textbf{Architectural Design Choices.}}
Table~\ref{tab:app_design} summarizes supplementary ablations covering sparse far-slot layout, denoising schedule order, wrist future prediction, auxiliary geometric supervision, and cross-dataset IDM pretraining.

\begin{table}[htbp]
  \centering
  \caption{\textbf{Additional ablations and architectural design choices across benchmarks.}}
  \label{tab:app_design}
  \footnotesize
  \setlength{\tabcolsep}{6pt}
  \begin{adjustbox}{max width=\linewidth}
  \begin{tabular}{@{}lll@{}}
    \toprule
    \textbf{Design Choice / Variant} & \textbf{Benchmark / Setting} & \textbf{Paired $\Delta$ / Result} \\
    \midrule
    Dense 32 future slots & LIBERO (vs.\ sparse far slots) & Para $-11.2$ (Pos flat) \\
    Single far slot ($k{=}16$) & LIBERO Far-place / LGX & Far-place $-53.3$ / LGX $-3.8$ \\
    Alternative denoising orders & RoboTwin (vs.\ default roll) & $-5.1$ / $-3.9$ / $-1.4$ \\
    Deterministic / Sync rollout & RoboTwin 10-task Easy & $+1.1$ / $-7.9$ ($p{=}.063$) \\
    Far-slot EE displacement head & RoboTwin & $-8.8$ ($p{=}.015$) \\
    Far-slot loss up-weighting & RoboTwin & Neutral / slightly negative \\
    Joint wrist future prediction & RoboTwin offline plan error & Offline $E_{\text{plan}} \times 3.05$ \\
    Multi-layer concat / DINOv3-B & RoboTwin & No net gain over DINOv2/v3-S \\
    Cross-dataset IDM pretraining & RoboTwin (DROID/RoboMIND) & No net gain \\
    \bottomrule
  \end{tabular}
  \end{adjustbox}
\end{table}

\paragraph{\textbf{Simulation TE and Streaming KV.}}
(1)~\textbf{Simulation Delay and TE:} in exact-tracking simulation under action delay ($\text{exec}{=}2 \le d$, $d{=}2,4$), disabling TE causes consecutive action chunks to enter period-2/3 oscillations, collapsing success from $\sim$74\% to 2.6--3.4\% (and 26.3\% vs.\ 73.6\% even at $d{=}0$), which light TE completely resolves. On real hardware, low-latency 1--2 step execution and physical joint damping prevent chunk oscillation: directly executing the latest chunk (no TE) and light TE (0.01) achieve comparable completion, with light TE further smoothing motion.
(2)~\textbf{Streaming Causal KV Backbone:} folding historical frames directly into the 12-layer backbone with frame-causal attention and cross-step KV caching gains +4.7\,pp (Sync: 80.7 vs.\ 76.3\%) and +4.4\,pp (Async: 80.5 vs.\ 76.3\%) on a RoboTwin 50-task dev split (600 Easy + 600 Hard). However, synchronous latency rises to 136.9\,ms (vs.\ 50.7\,ms default) and total background GPU compute rises $\sim$2.6$\times$ (134.0 vs.\ 51.5\,ms, with Async masking part of the wait to 41.3\,ms), constraining single-GPU real-time throughput; hence our main architecture retains the compact context encoder.

\paragraph{\textbf{2D Augmentation and Camera Dropout.}}
Without 3D re-rendering assets, our 2D augmentation protocol generates 3 offline pixel-augmented copies per demonstration on RoboTwin (4 on LIBERO) using photometric jitter, episode-consistent low-frequency Fourier domain adaptation (FDA), static-background random patches, and mild main-view geometric perturbation (sharing appearance parameters across simultaneous cameras).
To confirm that gains do not stem from memorizing the 3 training copies ($v_1, v_2, v_3$), we generate an unseen 4th copy ($v_4$) on RoboTwin and measure offline prediction errors across 2,048 anchors: WM flow-matching loss is clean 0.2140 / $v_2$ 0.2340 / $v_3$ 0.2341 / $v_4$ 0.2365 (only $\sim$1\% above seen copies); $t{+}0$ clean-feature reconstruction MSE is 0.0047 / 0.1265 / 0.1269 / 0.1378 (far below the 0.85 raw augmented input error); and downstream IDM normalized action NMSE is 0.0001 / 0.0005 / 0.0007 / 0.0007, confirming genuine generalization to unseen 2D shifts.
On LIBERO 2D, symmetric camera dropout adds only +0.18\,pp on LIBERO-Plus (n.s.), while asymmetric dropout (0.3 main / 0.1 wrist) nudges large external-camera rotations by +2.13\,pp to 12.3\% ($p{=}.080$) at the cost of $-$1.30\,pp on Std (95.2\%), showing that view dropout alone cannot substitute for feature canonicalization (+4.27\,pp) or solve large camera rotations.

\begin{figure}[htbp]
  \centering
  \includegraphics[width=\linewidth]{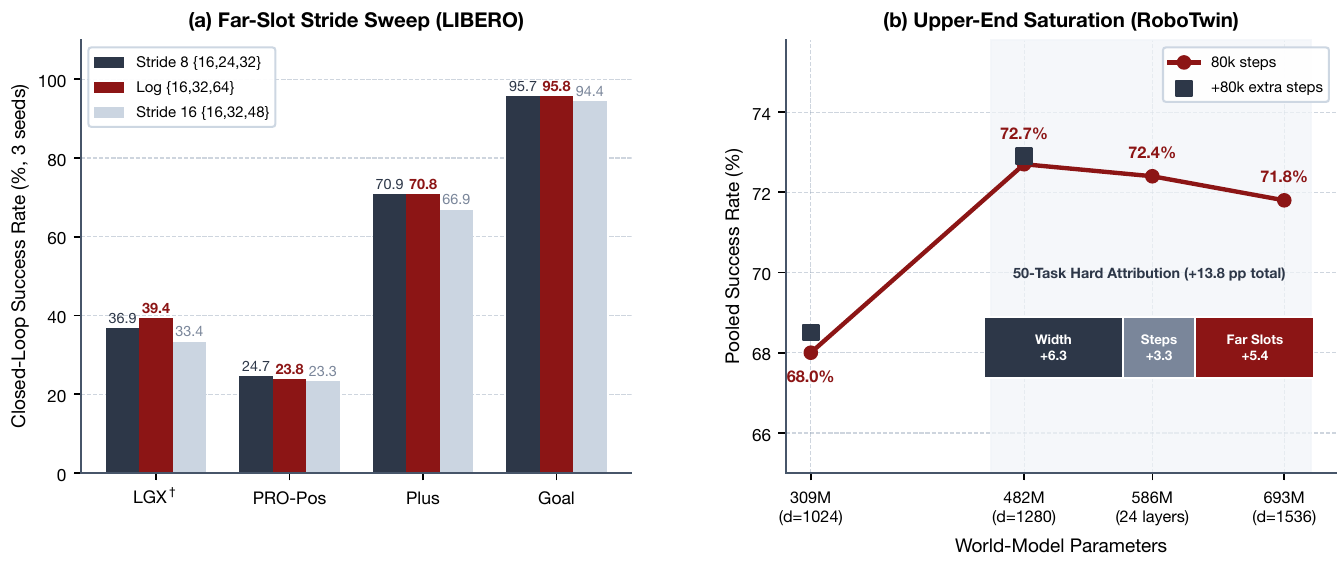}
  \caption{\textbf{Supplementary horizon-stride sweep and upper-end capacity scaling.}
    (a)~Fixed 3-slot far-horizon stride sweep on LIBERO Goal (3 seeds).
    (b)~RoboTwin upper-end WM scaling flattens near 480M parameters even with +80k extra steps; inset decomposes the +13.8\,pp 50-task Hard gain across width, training steps, and far slots (non-additive).}
  \label{fig:app_curves}
\end{figure}

\paragraph{\textbf{Horizon Stride and Additional Scaling.}}
Figure~\ref{fig:app_curves} reports our fixed-token far-slot stride sweep and RoboTwin upper-end saturation checks.
With a fixed 3-slot far-horizon budget on LIBERO Goal (3 seeds, Figure~\ref{fig:app_curves}a), uniform stride $k{=}8$ ($\{16,24,32\}$) and log-spaced slots ($\{16,32,64\}$) both outperform overly sparse $k{=}16$ across all four metrics.
In RoboTwin upper-end scaling (Figure~\ref{fig:app_curves}b), growing the WM from 309M to 482M adds +4.7\,pp, after which widening to 693M, deepening to 586M, or doubling training steps (+80k, +0.10\,pp) stays flat.
On MIKASA-Robo-VLA under a fixed 40k-step budget (2 seeds per size), 14-task Avg scales as 11.8M (6.43\%) $\to$ 25.4M (6.54\%) $\to$ 55.8M (50.08\%, seeds 46.79\% / 53.36\%) $\to$ 175.6M (48.07\%); feeding expert visual plans to the same IDM reaches 60.43\% overall and 85.0\% on relational-binding tasks (vs.\ 14--23\% with WM plans), indicating that 55M already reaches the current world-model planning ceiling under this recipe.

\paragraph{\textbf{Far-Slot Ablation and Mechanism Tables.}}
Table~\ref{tab:far_ablation} provides exact success rates, training seed counts, task-cluster counts, two-sided sign-flip permutation $p$-values, and Holm-Bonferroni significance indicators for Figure~\ref{fig:far_bars} (\S\ref{sec:far_ablation}); Table~\ref{tab:mechanisms} provides the full paired numerical breakdown accompanying Figure~\ref{fig:mechanisms} (\S\ref{sec:mechanisms}).

\begin{table}[htbp]
  \centering
  \caption{\textbf{Controlled far-slot ablations and exact task-cluster permutation tests ($^{\ast}$: Holm-adjusted $p{<}.05$).}
    Every row holds architecture, data, IDM, and inference identical except removing sparse far slots (accompanying Figure~\ref{fig:far_bars}).}
  \label{tab:far_ablation}
  \footnotesize
  \setlength{\tabcolsep}{4.5pt}
  \begin{adjustbox}{max width=\linewidth}
  \begin{tabular}{@{}llcccccc@{}}
    \toprule
    \textbf{Group / Scale} & \textbf{Benchmark / Setting} & \textbf{w/o Far (\%)} & \textbf{w/ Far (\%)} & \textbf{$\Delta$ (pp)} & \textbf{Seeds} & \textbf{Clusters} & \textbf{Perm.\ $p$} \\
    \midrule
    \multirow{4}{*}{LIBERO (Compact, $d{=}512$)}
      & PRO-Pos & 3.8 & 15.4 & \textbf{+11.5}$^{\ast}$ & 2 & 40 & $2\times 10^{-6}$ \\
      & LGX$^\dagger$ & 19.5 & 28.8 & \textbf{+9.4}$^{\ast}$ & 2 & 34 & $4.4\times 10^{-4}$ \\
      & Para$^\dagger$ (Multi-init) & 89.5 & 94.6 & \textbf{+5.2} & 3 & 10 & $.031$ \\
      & Plus & 75.9 & 79.0 & \textbf{+3.1} & 2 & 40 & $.0067$ \\
    \midrule
    \multirow{2}{*}{Alt.\ Formulations ($d{=}512$)}
      & Task-code (LGX$^\dagger$) & 15.2 & 36.0 & \textbf{+20.8} & 2 & 10 & $.012$ \\
      & Det.\ WM (LGX$^\dagger$ / PRO-Pos) & 20.2 / 8.0 & 41.8 / 25.0 & \textbf{+21.7}$^{\ast}$ / \textbf{+17.0} & 2 & 10 & $.002$ / $.047$ \\
    \midrule
    \multirow{2}{*}{RoboTwin 2.0}
      & Clean ($d{=}512$, Easy) & 45.1 & 51.9 & \textbf{+6.8}$^{\ast}$ & 1 & 50 & $1.1\times 10^{-4}$ \\
      & 3D ($d{=}1280$, Easy / Hard) & 74.5 / 50.5 & 85.4 / 61.2 & \textbf{+10.9}$^{\ast}$ / \textbf{+10.7}$^{\ast}$ & 1 & 50 & $10^{-4}$ / $.0012$ \\
    \midrule
    \multirow{2}{*}{LIBERO (Full, $d{=}1024$)}
      & PRO-Pos & 37.4 & 34.9 & $-2.5$ & 1 & 40 & $.469$ \\
      & LGX$^\dagger$ & 27.7 & 28.2 & $+0.5$ & 1 & 34 & $.875$ \\
    \bottomrule
  \end{tabular}
  \end{adjustbox}
\end{table}

\begin{table}[htbp]
  \centering
  \caption{\textbf{Core mechanism analysis: far-slot utilization, plan bottleneck, and surprise replanning (SR in \%).}
    All rows report paired differences (Variant $-$ Base) over matched episodes; slashes separate metrics within the same comparison, and ``+Recov.'' adds a 10\% recovery boost on RoboTwin. Statistical protocols appear in Appendix~\ref{app:impl}.}
  \label{tab:mechanisms}
  \footnotesize
  \setlength{\tabcolsep}{6pt}
  \begin{adjustbox}{max width=\linewidth}
  \begin{tabular}{@{}llccc@{}}
    \toprule
    \textbf{Comparison (Variant vs.\ Base)} & \textbf{Benchmark / Metric} & \textbf{Base} & \textbf{Variant} & \textbf{$\Delta$ (pp)} \\
    \midrule
    \multicolumn{5}{@{}l}{\textit{\textbf{Training Shaping vs.\ Inference Participation \& Rolling Interaction}}} \\
    Train-only far slots vs.\ w/o Far & LIBERO Goal (LGX$^\dagger$ / Pos) & 20.2 / 8.0 & 32.7 / 16.3 & \textbf{+12.5 / +8.3} \\
    Full vs.\ Train-only far slots & LIBERO Goal (LGX$^\dagger$ / Std) & 32.7 / 90.9 & 38.5 / 95.3 & \textbf{+5.8 / +4.4} \\
    Rolling vs.\ Sync (w/ Far) & LIBERO PRO-Pos & 29.0 & 42.0 & \textbf{+13.0} \\
    Rolling vs.\ Sync (w/o Far) & LIBERO PRO-Pos & 13.0 & 12.0 & $-$1.0 \\
    \midrule
    \multicolumn{5}{@{}l}{\textit{\textbf{Plan Bottleneck, Language Grounding, and Surprise Replanning}}} \\
    \oursrow Oracle vs.\ WM & RoboTwin 10-task & 82.0 & \textbf{97.0} & \textbf{+14.1} \\
    \oursrow Oracle vs.\ WM & MIKASA RC-Long & 14.0 & \textbf{76.0} & \textbf{+62.0} \\
    Enlarged IDM vs.\ Default & RoboTwin Easy & 78.2 & 73.1 & $-$5.1 \\
    Self-trained IDM vs.\ Default & RoboTwin Hard & 62.8 & 64.2 & +1.5 \\
    Task-code vs.\ Language & LIBERO Multi-init Para$^\dagger$ & 95.4 & 88.2 & \textbf{$-$7.2} \\
    Surprise replanning vs.\ Default & RoboTwin (Std / +Recov.) & 75.8 / 76.8 & 76.5 / 77.8 & +1.1 / +1.0 \\
    Surprise replanning vs.\ Default & MIKASA & 47.9 & 45.9 & $-$2.0 \\
    \bottomrule
  \end{tabular}
  \end{adjustbox}
\end{table}

\FloatBarrier

\section{Evaluation Checks and MIKASA Analysis}
\label{app:audit}

\paragraph{\textbf{RoboTwin 2.0 Evaluation Checks.}}
To verify that our RoboTwin~2.0 results are robust to rendering settings, evaluation-loop implementation, and test-seed selection, we run three paired checks on the same checkpoint (73.17\% Avg over 50 tasks; Table~\ref{tab:app_audit}).
None of the three checks shows a significant difference under task-cluster permutation testing: enabling official OIDN ray-tracing denoising shifts Avg by $-$0.11\,pp ($p{=}.88$), switching to the official evaluation loop shifts Avg by $-$0.81\,pp ($p{=}.50$), and evaluating on an unseen test seed block yields 82.26 / 63.88 / 73.07\% (+0.10\,pp, $p{=}.89$).

\begin{table}[htbp]
  \centering
  \caption{\textbf{Evaluation sensitivity checks on RoboTwin 2.0.}
    All three paired checks evaluate the same checkpoint against the 73.17\% reference over 50 task clusters.}
  \label{tab:app_audit}
  \footnotesize
  \setlength{\tabcolsep}{6pt}
  \begin{adjustbox}{max width=\linewidth}
  \begin{tabular}{@{}llccc@{}}
    \toprule
    \textbf{Check Dimension} & \textbf{Paired Comparison} & \textbf{$\Delta$ Avg (pp)} & \textbf{95\% Cluster CI} & \textbf{$p$-value} \\
    \midrule
    Rendering domain (official OIDN) & Official OIDN vs.\ default & $-0.11$ & $[-1.43,\,+1.22]$ & $.88$ \\
    Evaluation loop equivalence & Official loop vs.\ parallel eval & $-0.81$ & $[-3.04,\,+1.48]$ & $.50$ \\
    Unseen held-out test seeds & New seed block (73.07\%) vs.\ ref.\ (73.17\%) & $+0.10$ & $[-1.09,\,+1.32]$ & $.89$ \\
    \bottomrule
  \end{tabular}
  \end{adjustbox}
\end{table}

\paragraph{\textbf{MIKASA Analysis.}}
On MIKASA-Robo-VLA (14 tasks $\times$ 100 episodes), the controlled WM-side ablations in the bottom block of Table~\ref{tab:mikasa} average 3 training seeds (40k steps is converged; continuing to 80k shifts Avg by $-$2.4\,pp, $p{=}.089$), with the full-history + far-slot reference leading the no-history control by +16.4\,pp overall ($p{=}.0013$).
In the encoder-swap control, switching to DINOv2-S under the head-only single IDM drops 14-task Avg from 43.4\% to 19.1\%, whereas pairing the same DINOv2-S world model with the full wrist IDM ensemble restores performance to 44.0\% ($-$3.1\,pp vs.\ matched-seed DINOv3-S at 47.1\%, $p{=}.52$), showing that the bottleneck lies in action decoding under the head-only IDM.

\end{document}